\RequirePackage{fix-cm}
\documentclass[10pt,letterpaper]{article}
\ifdefined\pdfminorversion\pdfminorversion=7\relax\fi
\usepackage{microtype,graphicx,booktabs,makecell,tabularx}
\usepackage[table]{xcolor}
\usepackage{pifont,amsmath,amssymb}
\usepackage{touchicl}
\newcolumntype{Y}{>{\centering\arraybackslash}X}
\newcommand{\experimentstyle}{%
  \footnotesize
  \setlength{\tabcolsep}{2pt}%
  \setlength{\aboverulesep}{1.8pt}%
  \setlength{\belowrulesep}{1.8pt}%
  \renewcommand{\arraystretch}{1.04}%
}
\newcommand{\ProjectURL}{https://jeffry-wen.github.io/TouchICL-Project-Page/}
\newcommand{\PaperTitle}{TouchICL: Efficient and Evolving Tactile In-Context Learning for Contact-Rich Robot Manipulation}
\hypersetup{pdftitle={\PaperTitle},
  pdfauthor={Jiawen Wen, Yichi Zhang, Xidong Zhang, Xuewei Huang, Wenxuan Song, Yutian Zhang, Fucai Zhu, Haoang Li, Xiaowen Chu, Weihao Yuan},
  pdfkeywords={Robot Manipulation, Tactile Sensing, In-Context Learning}}
\begin{document}
\thispagestyle{plain}
\begingroup
\setlength{\parskip}{0pt}
\centering
{\fontsize{18}{21}\selectfont\bfseries
TouchICL: Efficient and Evolving Tactile In-Context Learning\\
for Contact-Rich Robot Manipulation\par}
\vspace{9pt}
{\fontsize{12}{15}\selectfont\bfseries
Jiawen Wen\aff{1,*}\quad Yichi Zhang\aff{2,5,*}\quad Xidong Zhang\aff{2,5}\quad
Xuewei Huang\aff{1}\quad Wenxuan Song\aff{1}\\
Yutian Zhang\aff{3}\quad Fucai Zhu\aff{5}\quad Haoang Li\aff{1}\quad
Xiaowen Chu\aff{1}\quad Weihao Yuan\aff{4,5,\textdagger}\par}
\vspace{5pt}
{\fontsize{10}{12}\selectfont
\aff{1}The Hong Kong University of Science and Technology (Guangzhou)\\
\aff{2}Harbin Institute of Technology\qquad \aff{3}Zhejiang University\\
\aff{4}Nanjing University\qquad \aff{5}Daimon Robotics\par}
\vspace{3pt}
{\small\aff{*}Equal contribution\qquad \aff{\textdagger}Corresponding author\par}
\vspace{5pt}
{\color{LinkInk}\bfseries Project Page\enspace\href{\ProjectURL}{\normalfont\small\ttfamily\ProjectURL}\par}
\endgroup
\vspace{7pt}{\color{LinkInk!40}\hrule height .5pt}\vspace{7pt}
\begingroup
\setlength{\parskip}{0pt}
{\centering\large\bfseries Abstract\par}
\vspace{4pt}
Frontier vision-language models (VLMs) with native visuo-tactile understanding have catalyzed robot-use agents (RUAs) for contact-rich manipulation, yet translating this perceptual capability into efficient, reliable closed-loop control remains challenging under rapid physical contact dynamics.
While existing tactile in-context learning (ICL) RUAs append touch as passive input tokens, they still face three coupled bottlenecks: context-density mismatch, reasoning granularity mismatch, and limited contact responsiveness and adaptability.
To resolve these architectural bottlenecks, we propose \textbf{TouchICL}, a training-free framework that organizes tactile experience by three physical roles.
Our approach integrates three coordinated components: (1) Contact-Aware Context Construction (CCC), which segments demonstrations around tactile transitions to preserve key contact information and cut demonstration token overhead; (2) Adaptive Reasoning Granularity (ARG), which leverages contact-aware demonstrations alongside live observations to adapt action granularity, reducing redundant VLM calls while preserving contact precision; and (3) Reactive Interruption and Self-Evolving Tactile Skills, which pairs local high-frequency tactile monitoring against full demonstrations to interrupt anomalies mid-chunk with a self-evolving tactile skill library for active probing and recovery.
Extensive evaluations on GPT-6 Astra across UniVTAC, OpenViTac, TacMind, and real-world tasks show that TouchICL consistently outperforms existing tactile ICL baselines in success rate, inference efficiency, and physical reliability.
\par\endgroup
\vfill\noindent
\begin{minipage}{\linewidth}
\centering
    \includegraphics[width=\textwidth]{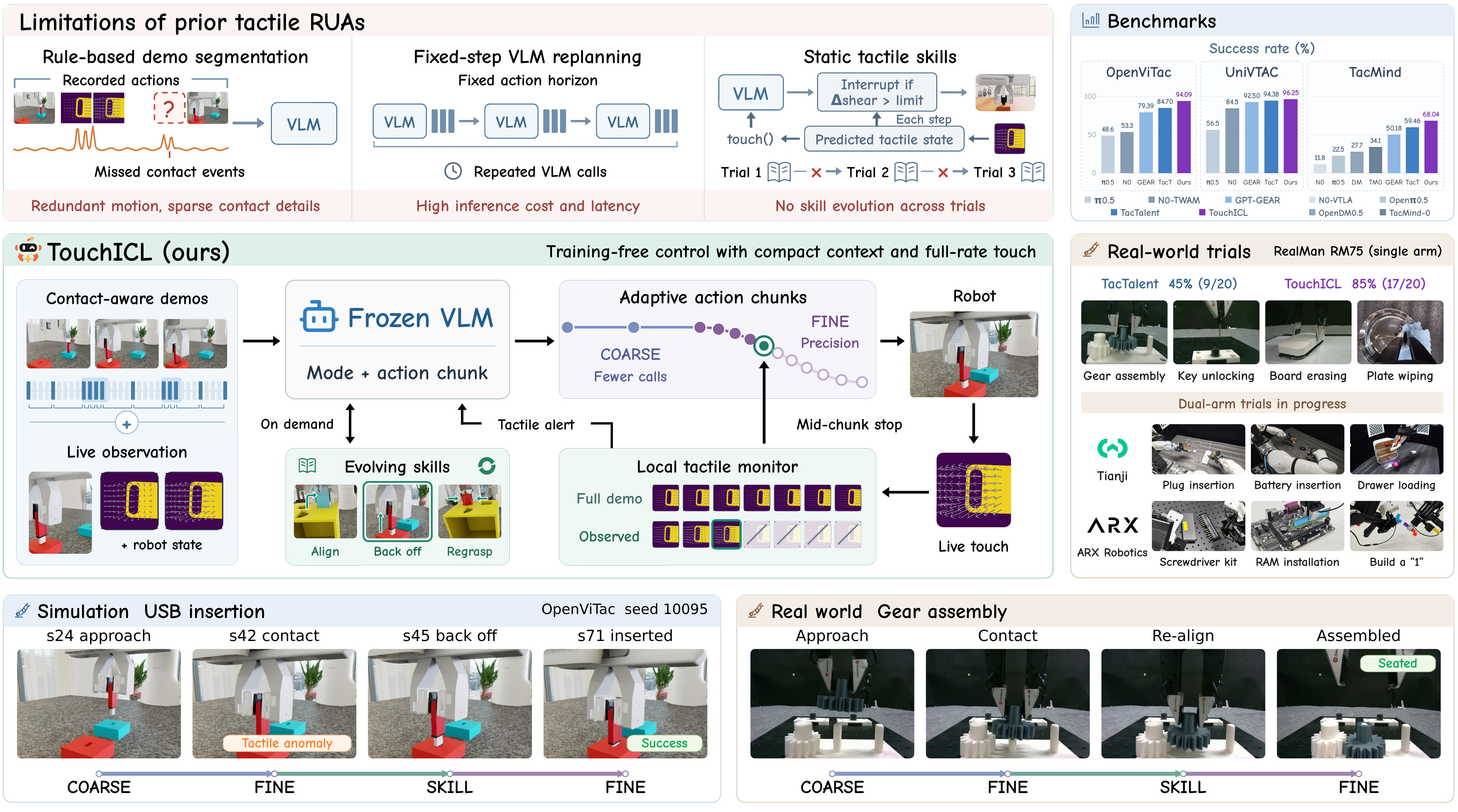}
\captionsetup{hypcap=false}\captionof{figure}{\textbf{TouchICL for contact-rich manipulation.}
In prior tactile RUAs (top left), rule-based segmentation can miss brief contacts, short fixed action chunks require frequent VLM calls, and static skills cannot improve across trials.
TouchICL segments demonstrations around contact transitions (blue), adapts action granularity from approach to alignment (purple), and combines mid-chunk tactile interruption with skills refined through offline reflection (green).
The right panels summarize simulation and real-world results. OpenViTac uses the 11-task mean.
The bottom row shows TouchICL backing off during simulated USB insertion and realigning a gear on the RealMan robotic arm.}
    \label{fig:teaser}
\end{minipage}
\par
\twocolumn
\section{Introduction}
\label{sec:intro}

Large pretrained vision-language models (VLMs) have catalyzed robot-use agents (RUAs) that unify high-level reasoning with robotic action~\citep{cheng2026context,guo2026transferringintelligencevlmsrobotic,tang2026trainingreasoningmodelssimulation,guo2026fastruaposttrainingrealtimerobotuse}.
Compared with vision-language-action (VLA) policies that often overfit training trajectories, RUAs leverage general world intelligence to generalize across diverse tasks and scenes.
In this work, we focus on training-free, in-context learning (ICL) RUAs that adapt frozen VLMs to new tasks from a few demonstrations~\citep{liu2026roboicl,zhou2026large}.
Frontier models such as GPT-6 Astra already exhibit strong native visuo-tactile understanding, extending tactile RUAs to contact-rich tasks under visual occlusion~\citep{yang2026gpt,wang2026embodied,xue2025reactive,yu2023mimictouch}.
Yet directly plugging native visuo-tactile perception into ICL-RUA pipelines still fails to ensure reliable and efficient contact-rich manipulation, due to an architectural mismatch between discrete, chunk-based reasoning engines and continuous, high-frequency contact dynamics.

Specifically, existing tactile ICL frameworks largely treat tactile observations as passive input tokens, appending them uniformly alongside visual frames in demonstration and history contexts~\citep{yang2026gpt,wang2026embodied}.
Even with strong native visuo-tactile perception, this uniform prompting interface leaves three coupled bottlenecks unresolved.
\textbf{(1) Context-density mismatch.}
Contact-rich trajectories alternate between lengthy, low-entropy free-space motions and brief, decisive contact transitions.
Uniform sampling or indiscriminate tactile appending conflates global task progression with local contact boundaries~\citep{shi2023waypoint,belkhale2023hydra}, wasting context capacity on redundant motion while under-representing critical contact transitions.
\textbf{(2) Reasoning granularity mismatch.}
A uniform reasoning cadence fails to match planning effort to stage-wise physical difficulty, forcing an inherent efficiency--precision trade-off between redundant VLM queries during simple transport and insufficient precision during intricate alignment~\citep{liu2026roboicl,yang2026gpt}.
\textbf{(3) Limited contact responsiveness and adaptability.}
Whenever VLM planning executes via open-loop action chunks over slower reasoning cycles, unintended contact forces can escalate rapidly mid-chunk without local monitoring, causing \emph{intra-chunk blindness}~\citep{black2026real}.
Moreover, few-shot demonstrations capture only static, \emph{nominal} trajectories; they neither provide reusable procedural strategies for active tactile probing (e.g., weighing or compliance testing) and embodiment-specific failure recovery, nor accumulate such tactile experience across trials~\citep{laskey2017dart,sharma2026roboarcade,lin2026failsafe}.

To resolve these bottlenecks, we introduce \textbf{TouchICL}, a training-free robotic ICL framework that \textbf{organizes tactile experience according to three distinct physical roles} (Fig.~\ref{fig:teaser}).
First, for the \emph{structural role}, \textbf{Contact-Aware Context Construction (CCC)} uses tactile deformation and shear cues as physical event boundaries to adaptively segment demonstrations.
It sparsely compresses free-space motion while densely preserving contact transitions in a compact context ($\mathcal{C}_{\mathrm{demo}}$), retaining key contact information while substantially reducing demonstration token overhead.
Second, for the \emph{scheduling role}, \textbf{Adaptive Reasoning Granularity (ARG)} complements CCC by adapting action granularity to the current manipulation stage.
Drawing on contact-aware demonstrations, live observations, and execution history, the frozen VLM dynamically switches between large-stride coarse chunks in free space and fine-grained chunks during contact-critical phases, reducing redundant reasoning calls while maintaining high precision at contact.
Third, for the \emph{execution role}, \textbf{Reactive Interruption and Self-Evolving Tactile Skills} enhances both contact responsiveness and procedural adaptability.
During fine manipulation, a local high-frequency tactile monitor continuously retrieves and matches live signals against the full demonstrations ($\mathcal{D}$) to interrupt anomalous chunks mid-execution.
In parallel, the VLM retrieves targeted procedures on demand from a tactile skill library ($\mathcal{C}_{\mathrm{skill}}$), supporting both proactive probing during nominal control and reactive recovery upon interruption.
Initialized with human tactile priors, $\mathcal{C}_{\mathrm{skill}}$ can further evolve across trials through offline reflection.

We evaluate TouchICL on GPT-6 Astra across 49 simulation tasks (UniVTAC, OpenViTac, and TacMind~\citep{chen2026univtac,wu2026openvitac,shi2026tacmind}) and four real-world tasks.
In simulation, TouchICL outperforms TacTalent under the same base model, lifting mean success from 78.59\% to 85.92\% while reducing TacMind episode time by 57.0\% and token usage by 60.7\%.
In real-world deployment, it improves task success from 45.0\% (9/20) to 85.0\% (17/20).

Our main contributions are threefold:
\begin{itemize}\raggedright
    \item \textbf{Contact-Aware Context Construction (CCC):}
    Tactile-guided demonstration segmentation that separates global task topology from local contact boundaries into a compact context ($\mathcal{C}_{\mathrm{demo}}$), preserving critical contact information while substantially reducing demonstration token overhead.

    \item \textbf{Adaptive Reasoning Granularity (ARG):}
    Adaptive coarse-to-fine action chunking that combines contact-aware demonstration context with online feedback to reduce redundant VLM calls in free space while maintaining precision at contact.

    \item \textbf{Reactive Interruption and Self-Evolving Tactile Skills:}
    A training-free closed-loop mechanism pairing a local high-frequency tactile monitor with a self-evolving tactile skill library ($\mathcal{C}_{\mathrm{skill}}$), enabling frozen VLMs to handle intra-chunk deviations, perform active probing, and accumulate tactile experience across trials.
\end{itemize}

\section{Related Work}
\label{sec:related_work}

\subsection{Tactile Context Representation and Action Granularity}
Addressing the representation and granularity mismatches in tactile RUAs requires rethinking how demonstrations are segmented and how execution cadence is scheduled.
Existing robotic ICL pipelines typically anchor context to recorded action blocks~\citep{liu2026roboicl,yang2026gpt} or coarse semantic events such as grasps and releases~\citep{bao2026recursivevideoincontextlearning}.
Closest to our representation, Tactile-ETA uses tactile changes to select an additional frame pair \emph{within} each recorded movement~\citep{wang2026embodied}.
However, because segment boundaries remain dictated by the recorded action commands, lengthy approaches still inflate free-space tokens, while multi-contact motions (e.g., contacting and sliding along a rim) compete for a single intermediate frame pair.
Separately, PHASE lets physical contact define segment boundaries, but only to retrieve phase-matched data for policy training~\citep{siburian2026phasecomplianceenabledtactilephase}; meanwhile, adaptive chunking methods adjust execution horizons using action entropy or predicted motion speed~\citep{liang2026adaptive,Nie2026PACEPC}, optimizing online granularity independently of offline demonstration structure.
In contrast, TouchICL jointly addresses demonstration representation and online action scheduling within a training-free framework.
CCC uses tactile deformation and shear to guide demonstration segmentation, compressing redundant free-space motion while preserving contact transitions.
ARG complements this representation by adapting action strides online using the resulting context together with live observations and execution history.

\subsection{Reactive Tactile Execution and Evolving Tactile Skills}
Bridging the timescale mismatch and static-demonstration experience gap demands both intra-chunk physical responsiveness and reusable tactile strategies.
Most tactile RUAs incorporate touch \emph{between} commands~\citep{wang2026embodied}, adapt VLM review intervals~\citep{lin2026fastharnessexperiencedrivenreviewscheduling}, or reduce per-step decision latency via perception tools and post-training~\citep{guo2026fastruaposttrainingrealtimerobotuse}.
Yet none of these eliminate \emph{intra-chunk blindness} when contact forces spike mid-execution.
Local tactile feedback relies on learned controllers
~\citep{xue2025reactive} or primitive-specific force
regulation~\citep{sun2026forceharnessturningforceaction}.
CaTS~\citep{li2026codetactilesupervisorgrounding} enables local tactile supervision,
yet its precompiled responses limit adaptation to
unforeseen contact conditions.
Meanwhile, tactile retrieval methods such as TaMeSo-bot query demonstrations to directly output the next action~\citep{Kamijo_2026}.
TouchICL repurposes retrieval as a training-free \emph{execution reflex}: our local monitor continuously matches live touch against full-rate demonstrations ($\mathcal{D}$) to interrupt anomalous chunks mid-flight without waiting for VLM inference.
Beyond interruption, contact-rich tasks require procedural strategies for both active probing---which can itself induce slip~\citep{yang2026gpt}---and anomaly recovery.
Prior works address these separately through precompiled recovery graphs~\citep{xu2026reaction}, cross-trial recovery refinement~\citep{cui2026agentguardselfimprovingruntime}, static demonstration-derived probing and correction rules~\citep{wang2026gpt6astraunderstandstouchoutperform}, or general skill evolution~\citep{xie2026explore}.
In contrast, TouchICL unifies proactive physical probing and reactive recovery within a single self-evolving tactile skill library ($\mathcal{C}_{\mathrm{skill}}$), allowing cross-trial reflection to jointly refine how frozen VLMs probe physical properties and recover from contact disturbances without weight updates.

\section{Method}
\label{sec:method}

\begin{figure*}[!t]
    \centering
    \includegraphics[width=\textwidth]{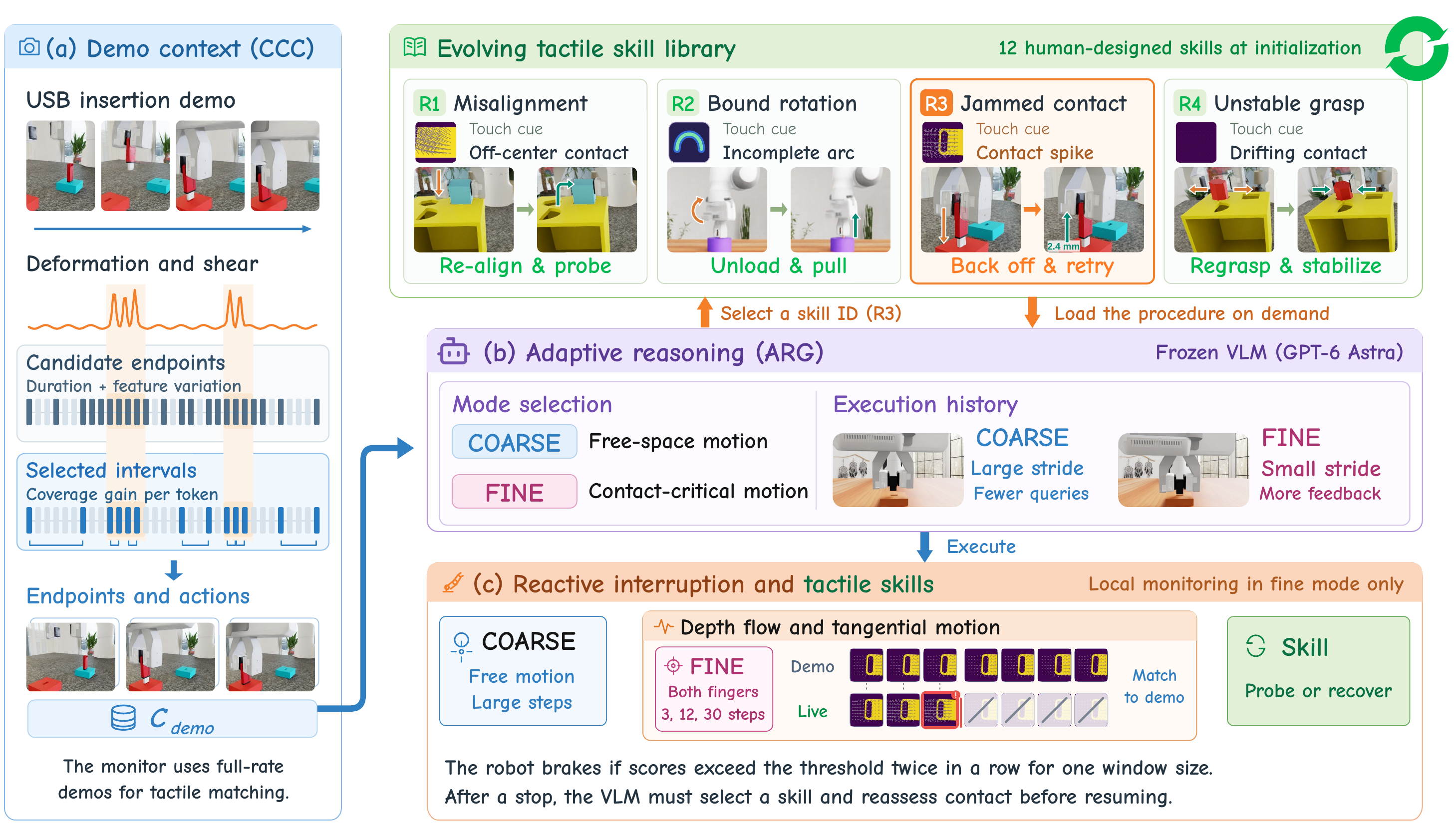}
    \caption{\textbf{TouchICL framework.}
    \textbf{(a)}~CCC selects intervals by coverage gain per token, retaining more endpoints near contact transitions.
    \textbf{(b)}~ARG uses the selected clips, live observations, and execution history to guide the frozen VLM's choice of coarse or fine motion.
    \textbf{(c)}~During fine motion, a local monitor matches live touch against full-rate demonstrations and interrupts anomalous chunks. The VLM can select a skill proactively and must do so after an interruption. R1--R4 illustrate skills from the evolving library.}
    \label{fig:method}
\end{figure*}

\subsection{Problem Formulation and Framework Overview}
Given a task instruction, a few multimodal demonstrations
$\mathcal{T}_{\mathrm{demo}}$, and a frozen VLM $\pi_\theta$,
TouchICL formulates closed-loop control as variable-length
action-chunk generation:
\begin{equation}
(m_t, H_t, A_t) \sim
\pi_\theta\bigl(\cdot \mid \mathcal{C}_{\mathrm{demo}}, o_t, s_t, h_t, \mathcal{C}_{\mathrm{skill},t}\bigr),
\label{eq:touchicl_policy}
\end{equation}
where $m_t \in \{\mathrm{coarse}, \mathrm{fine}, \mathrm{skill}\}$
selects the execution mode, $A_t = (a_t, \dots, a_{t+H_t-1})$
is an action chunk of bounded length $H_t$,
$o_t = (o_t^v, o_t^\tau)$ combines camera views $o_t^v$ and
tactile observations $o_t^\tau$, $s_t$ is the proprioceptive
robot state, and $h_t$ records executed actions and interruption
receipts. The VLM observes fingertip depth maps overlaid with
marker displacements, whereas the local monitor operates on
unannotated depth maps and raw marker coordinates. A fixed tool
interface exposes the applicability conditions of skills in the
tactile skill library $\mathcal{C}_{\mathrm{skill}}$; the active
skill context $\mathcal{C}_{\mathrm{skill},t}$ contains this
compact catalog along with any skill procedure retrieved on
demand. Each action specifies incremental end-effector pose
updates and a target gripper command under a shared control
frequency and uniform motion limits across all modes.

As illustrated in Fig.~\ref{fig:method}, TouchICL organizes
tactile experience according to three distinct physical roles.
Offline, \textbf{Contact-Aware Context Construction (CCC)}
fulfills the \emph{structural role}, segmenting demonstrations
around contact transitions into a compact context
$\mathcal{C}_{\mathrm{demo}}$ while indexing the full-rate
demonstrations $\mathcal{D}$ for online matching. Online,
\textbf{Adaptive Reasoning Granularity (ARG)} fulfills the
\emph{scheduling role}: conditioned on $\mathcal{C}_{\mathrm{demo}}$
and $h_t$, the frozen VLM switches between \emph{coarse} mode
(large per-step increments to traverse free space with fewer
queries) and \emph{fine} mode (small increments for precise
alignment under frequent feedback). Finally, \textbf{Reactive
Interruption and Self-Evolving Tactile Skills} fulfills the
\emph{execution role}: during \emph{fine}
manipulation, a local high-frequency monitor matches live
tactile motion against $\mathcal{D}$ to interrupt anomalous
chunks mid-execution, while the VLM retrieves procedures from
$\mathcal{C}_{\mathrm{skill}}$ for both proactive physical
probing and reactive recovery. The skill library stays frozen
during execution and can evolve across rounds via independent
trial reflection.

\subsection{Contact-Aware Context Construction}
Tactile deformation and local shear motion dictate where a
demonstration requires finer context resolution. For each
finger $f$, we extract a tactile descriptor
$b_i^f=(Q_q(|I_i^f-I_0^f|/255),\;Q_q(\|F_i^f\|_2))$, where
$I_i^f$ is the unannotated fingertip depth map, $F_i^f$ is the
adjacent-frame Farneb\"ack flow (with $F_0^f=0$), and $Q_q$
denotes a spatial quantile. These two terms capture contact
indentation relative to the initial state and instantaneous
tactile motion, respectively.

To prevent high-dimensional visual inputs from diluting
compact tactile cues, we apply explicit dimension
normalization and modality weighting. Let $\widetilde u_i^m$
denote the range-normalized, active channels for modality
$m\in\mathcal{M}$, spanning arm and gripper states ($s$),
bilateral tactile descriptors ($\tau$), and downsampled visual
intensities ($v$). We construct the fused feature vector as
\begin{equation}
x_i=\operatorname{Concat}_{m\in\mathcal{M}}
\left(
\sqrt{\frac{\lambda_m}{d_m\sum_{\ell\in\mathcal{M}}\lambda_\ell}}
\,\widetilde u_i^m
\right),
\label{eq:touchicl_weighted_features}
\end{equation}
where $d_m$ counts the retained channels in modality $m$. We
set $\lambda_s:\lambda_\tau:\lambda_v=1:1:0.1$, ensuring that
tactile evidence matches proprioception and is not overwhelmed
by raw visual appearance. Appending normalized demonstration
time yields $z_i$, defining Gaussian similarity
$K_{ij}=\exp(-\|z_i-z_j\|_2^2/(2\sigma^2))$ and feature
variation $\delta_i=\|x_i-x_{i-1}\|_2$ ($\delta_0=0$).
Consequently, subtle tactile changes both separate distinct
contact states in $K_{ij}$ and amplify variation salience
$\delta_i$, even when camera observations remain nearly static
under occlusion.

We then formulate interval selection as cost-normalized
coverage maximization. The coverage of an interval set $S$ is
\begin{equation}
G(S)=\sum_{i\in U}\omega_i
\max_{(a,b)\in S}\max(K_{ia},K_{ib}),
\label{eq:touchicl_coverage}
\end{equation}
where $U$ combines temporal samples and high-variation frames,
and $\omega_i$ equally weights normalized duration and
accumulated feature variation to balance global task
progression with localized contact transitions. Given
candidate intervals and an initial cover $S_0$ from a greedy
endpoint proposal, we initialize $S=\emptyset$
($G(\emptyset)=0$) and iteratively select
\begin{equation}
e^\star=\arg\max_{e\in\mathcal{P}(S)}
\frac{G(S\cup\{e\})-G(S)}{\widehat c(e)},
\label{eq:touchicl_selection}
\end{equation}
where $\mathcal{P}(S)$ excludes intervals with overlapping
interiors and $\widehat c(e)$ estimates token costs for
endpoint images, state entries, and formatting. Selection
stops once $G(S)\geq\rho G(S_0)$.
Appendix~\ref{app:ccc} details $q$, $\sigma$, $\rho$, and the construction of $S_0$.

Each selected interval contributes its endpoint observations
and complete action sequence to $\mathcal{C}_{\mathrm{demo}}$,
sparsely compressing redundant free-space motion while densely
preserving critical contact transitions and reducing
demonstration token overhead. In parallel, the full-rate
demonstrations $\mathcal{D}$---comprising tactile sequences,
aligned robot states, and visual references---are indexed for
online tactile matching in Sec.~\ref{sec:method_skills}.

\subsection{Adaptive Reasoning Granularity}
CCC and ARG play complementary roles in allocating
reasoning effort across manipulation stages.
By preserving contact transitions while compressing
redundant free-space motion, $\mathcal{C}_{\mathrm{demo}}$ provides
contextual cues that can help the VLM distinguish
stages with different precision requirements.
During execution, ARG conditions the frozen VLM on
$\mathcal{C}_{\mathrm{demo}}$, current observations $o_t$, and
execution history $h_t$ to dynamically select between
\emph{coarse} and \emph{fine} modes, without requiring a separately
trained complexity classifier.

Because all modes share the same control frequency and
numerical action bounds, reasoning granularity is governed by
per-step pose increments and replanning cadence rather than
distinct low-level controllers. During unobstructed approaches
and transport, \emph{coarse} mode uses larger per-step
translation and rotation increments, traversing free space in
fewer steps and substantially reducing redundant VLM queries.
During contact-critical phases such as alignment, rotation,
insertion, and extraction, \emph{fine} mode adopts smaller
per-step increments for spatial precision, paired with more
frequent visuo-tactile feedback. In both modes, the VLM
dynamically selects the chunk length $H_t$ and terminates a
chunk whenever granularity should shift or fresh feedback is
needed. Its structured output specifies $m_t$, $H_t$, $H_t$
seven-dimensional actions, a brief rationale, and a tactile
skill identifier when applicable (full prompt and output
schemas are provided in the Appendix). High-frequency tactile
interruption is enabled exclusively during \emph{fine}
execution.

\subsection{Reactive Interruption and Self-Evolving Tactile Skills}
\label{sec:method_skills}

\noindent\textbf{Dual-Channel Tactile Monitoring.}
To mitigate intra-chunk blindness without waiting for VLM
inference, a local monitor evaluates two complementary tactile
motion channels at each eligible control step $t$ across
multi-scale windows $w\in\{3,12,30\}$, capturing both abrupt
contact spikes and gradual slip. For each finger $f$, frozen
DINOv3 features~\citep{simeoni2025dinov3} localize regions of
the depth map that have deformed since the initial frame, and
the depth channel takes the median of bidirectionally validated
Lucas--Kanade flow vectors within those regions. Complementing
depth flow, the tangential channel matches gel markers by their
undeformed coordinates and computes the coordinatewise median
displacement between window endpoints (requiring at least five
matched markers), remaining operative even when depth tracking
degrades.

For each channel $c$, the monitor retrieves reference windows
from the full demonstrations $\mathcal{D}$ with matching
hand-frame translation, rotation, gripper opening, and opening
change, then reranks candidates by initial camera appearance to
retain up to five matches. Let $u_{t,w}^{f,c}$ denote the
observed motion vector and $\mathcal{V}_{t,w}$ the set of
finger--channel pairs with a valid observation and at least
three valid references. For each pair, $\mu_{t,w}^{f,c}$ is the
coordinatewise median of the retrieved reference vectors, and
$r_{t,w}^{f,c}$ is their maximum Euclidean deviation from
$\mu_{t,w}^{f,c}$ plus a channel-specific tolerance margin
(0.75~pixels for depth and 1.5~pixels for tangential motion in
standardized tactile map coordinates). The normalized anomaly
score is
\begin{equation}
R_{t,w}=\max_{(f,c)\in\mathcal{V}_{t,w}}
\frac{\lVert u_{t,w}^{f,c}-\mu_{t,w}^{f,c}\rVert_2}
{\eta_c\,r_{t,w}^{f,c}},
\qquad \eta_c=4.
\label{eq:touchicl_anomaly}
\end{equation}
Taking the maximum across fingers and channels allows either
contact modality to flag a deviation, while windows without a
valid pair cannot trigger alerts. To prevent false triggers and
oscillatory braking, an interruption fires only if $R_{t,w}>1$
at two consecutive steps for the same $w$ while the gripper
holds an object in \emph{fine} mode with remaining actions,
discarding the rest of the chunk and braking locally.
Interruption is suppressed during \emph{skill} execution and
for a two-chunk cooldown upon resuming \emph{fine} mode.

\noindent\textbf{Proactive and Reactive Skill Selection.}
The initial tactile skill library $\mathcal{C}_{\mathrm{skill}}$
contains 12 human-derived procedural skills covering both
active probing and contact recovery. The selection tool exposes
only each skill's identifier and applicability condition,
returning the full procedure and reassessment criteria on
demand. During nominal control, the VLM may proactively invoke
a skill up to twice per episode---for example, to perform
active physical probing (such as load-transfer or compliance
checks) or to resolve observed misalignment and stalled
progress. Upon a tactile interruption, skill selection becomes
mandatory without consuming this proactive allowance. After
each \emph{skill} chunk, the VLM inspects the latest
observations and execution receipt to decide whether to
continue skill execution or resume nominal control.

\noindent\textbf{Cross-Trial Skill Evolution.}
Main benchmark evaluations use the frozen initial library; when
cross-trial evolution is enabled, all episodes within a round
share the same frozen snapshot. At the end of each round, we
select one trial per task, prioritizing failures (even when no
skill was invoked) and sampling a successful trial if all runs
succeed. In an isolated session per task, a frozen VLM editor
reviews the shared library, controller observations, action and
tool histories, execution receipts, and terminal outcome, then
either leaves the library unchanged or proposes adding,
revising, or retiring one skill with cited execution steps.
Collected proposals undergo automated validation for format,
identifiers, length limits, and cited step indices; identical
edits are deduplicated while conflicting edits to the same
skill are discarded. The resulting library becomes the frozen
snapshot for the next round.

\section{Experiments}
\subsection{Experimental Setup}
\noindent\textbf{Evaluation Protocol.}
We evaluate GPT-GEAR~\citep{zhou2026large}, TacTalent~\citep{yang2026gpt}, and TouchICL on 49 manipulation tasks across three benchmarks, including UniVTAC~\citep{chen2026univtac}, OpenViTac~\citep{wu2026openvitac}, and TacMind~\citep{shi2026tacmind}.
All simulation experiments are conducted in Isaac Sim~5.1 using Astra~6.2 with high thinking effort.
Specifically, UniVTAC comprises 8 tasks, OpenViTac comprises 13 tasks (counting the three shapes in Insert Block v2 separately), and TacMind comprises 28 tasks.
We set an evaluation budget of 20 rollouts per task, following the same random seed settings of each benchmark.
We adopt the native success criteria of each benchmark and report the average success rate across its tasks.
The overall score is computed as the unweighted mean of the three benchmark scores.

\noindent\textbf{Real-World Tasks.}
We compare TouchICL with TacTalent on a RealMan RM75 arm
equipped with Daimon tactile sensors.
Two tasks require precise alignment. In gear assembly, the robot
seats a gear on a peg and meshes it with a neighboring gear.
In key unlocking, it turns and withdraws a key.
Two further tasks require sustained surface contact.
The robot removes handwriting from a board with an eraser
and wipes ink from a plate with a cloth.
We report success rates over five trials per method and task.

\subsection{Simulation Results}
As shown in Table~\ref{tab:simulation}, TouchICL achieves an overall success rate of \textbf{85.92\%} across the three benchmarks, outperforming TacTalent (78.59\%) and GPT-GEAR (74.48\%).
TouchICL consistently achieves the highest success rate on all three benchmarks, with the largest improvement over TacTalent observed on OpenViTac (11.54 percentage points).

\begin{table*}[!t]
\centering
\caption{\textbf{Simulation success rates (\%) across 49 tasks.}
\textbf{(a)~UniVTAC} (8 tasks);
\textbf{(b)~TacMind} (28 tasks, with category task counts in parentheses);
\textbf{(c)~OpenViTac}, where Mean~(11) averages the three Insert Block~v2 shapes (cube, half-cylinder, hexagon) before averaging across tasks, Mean~(13) counts each shape separately, ``all 3 shapes'' indicates a single combined rate reported by prior work, and dashes (--) mark unavailable scores; and
\textbf{(d)~Overall}, the unweighted mean across the three benchmarks using Mean~(13) for OpenViTac.
Rows below the horizontal rule in (a)--(c) are evaluated under the same GPT-6 Astra protocol.}
\label{tab:simulation}
\experimentstyle
\begin{minipage}[t]{0.592\linewidth}\vspace{0pt}
\setlength{\tabcolsep}{1.5pt}
\begin{tabularx}{\linewidth}{@{}lcc*{6}{Y}c@{}}
\toprule
\textbf{(a) UniVTAC} & \makecell{Grasp\\class.} & HDMI & Hole & Tube & \makecell{Lift\\bottle} & \makecell{Lift\\can} & \makecell{Pull\\key} & Shelf & \textbf{Mean} \\
\midrule
$\pi_{0.5}$ & 100 & 30 & 72 & 72 & 96 & 58 & 14 & 10 & 56.50 \\
UniVTAC-ACT & 99 & 28 & 24 & 56 & 71 & 29 & 46 & 31 & 48.0 \\
FTP-1 & 100 & 3 & 64 & 79 & 97 & 65 & 48 & 47 & 62.9 \\
\href{https://arxiv.org/pdf/2611.38632\#page=8}{\textcolor{black}{CaTS}} & 50 & 53.3 & 64.4 & 88.9 & 70 & 63.3 & 50 & 66.7 & 63.3 \\
VISTA & 100 & 40 & 55 & 95 & 80 & 92.5 & 97.5 & 87.5 & 80.9 \\
N$_0$-VTLA & 100 & 25 & 95 & 99 & 99 & 88 & 99 & 60 & 83.1 \\
N$_0$-TWAM & 94 & 68 & 99 & 98 & 58 & 93 & 79 & 87 & 84.5 \\
\href{https://arxiv.org/pdf/2612.01086\#page=6}{\textcolor{black}{Contact-WAM}} & 100 & 46 & 100 & 100 & 100 & 88 & 100 & 88 & 90.3 \\ % Akbari et al. (2026), Table 1.
TouchWAM & 100 & 80 & 100 & 99 & 98 & 74 & 99 & 94 & 93.0 \\
\midrule
GPT-GEAR & 100 & 100 & 65 & 95 & 100 & 80 & 100 & 100 & 92.50 \\
TacTalent & 100 & 90 & 100 & 75 & 100 & 100 & 90 & 100 & 94.38 \\
\rowcolor{gray!12}
\textbf{TouchICL} & 100 & 90 & 90 & 90 & 100 & 100 & 100 & 100 & \textbf{96.25} \\
\bottomrule\end{tabularx}
\end{minipage}\hfill
\begin{minipage}[t]{0.388\linewidth}\vspace{0pt}
\begin{tabularx}{\linewidth}{@{}l*{3}{Y}c@{}}
\toprule
\textbf{(b) TacMind} & \makecell{Dynamic\\(11)} & \makecell{Precision\\(6)} & \makecell{Recog.\\(11)} & \textbf{Mean} \\
\midrule
N$_0$-VTLA & 3.6 & 6.7 & 22.7 & 11.8 \\
ACT & 20.0 & 16.7 & 19.6 & 19.1 \\
Open$\pi_{0.5}$ & 3.2 & 12.5 & 47.3 & 22.5 \\
OpenDM & 16.4 & 10.8 & 48.2 & 27.7 \\
TacMind-0 & 19.1 & 20.8 & 56.4 & 34.1 \\
\midrule
GPT-GEAR & 24.55 & 20.83 & 91.82 & 50.18 \\
TacTalent & 43.18 & 29.17 & 92.27 & 59.46 \\
\rowcolor{gray!12}
\textbf{TouchICL} & 57.73 & 40.83 & 93.18 & \textbf{68.04} \\
\bottomrule\end{tabularx}
\par\medskip
\renewcommand{\arraystretch}{1.29}
\begin{tabularx}{\linewidth}{@{}lYYY@{}}
\toprule
\textbf{(d) Overall} & GPT-GEAR & TacTalent & \textbf{TouchICL} \\
\midrule
Mean (\%) & 74.48 & 78.59 & \textbf{85.92} \\
\bottomrule
\end{tabularx}
\end{minipage}
\par\smallskip
\setlength{\tabcolsep}{1.2pt}
\begin{tabularx}{\linewidth}{@{}lYYc*{10}{Y}cc@{}}
\toprule
\textbf{(c) OpenViTac} & \makecell{Empty\\can} & \makecell{Fragile\\chip} & Hardness & USB & \makecell{Block\\v1} & Cube & \makecell{Half\\cyl.} & Hex. & \makecell{Pull\\drawer} & \makecell{Rough.\\class.} & \makecell{Rough.\\regrasp} & \makecell{Gear\\pair} & Weight & \makecell{Mean\\(11)} & \makecell{\textbf{Mean}\\\textbf{(13)}} \\
\midrule
$\pi_{0.5}$ & 48 & 39 & 60 & 14 & 9 & \multicolumn{3}{c}{9.3 (all 3 shapes)} & 99 & 64 & 52 & 87 & 53 & 48.6 & -- \\
N$_0$-VTLA & -- & -- & -- & -- & -- & -- & -- & -- & -- & -- & -- & -- & -- & 51.1 & -- \\
N$_0$-TWAM & -- & -- & -- & -- & -- & -- & -- & -- & -- & -- & -- & -- & -- & 53.3 & -- \\
FTP-1 & 50 & 60 & 100 & 27 & 12 & \multicolumn{3}{c}{8.3 (all 3 shapes)} & 94 & 100 & 78 & 83 & 61 & 61.2 & -- \\
OpenVTLA & 73 & 69 & 99 & 27 & 11 & \multicolumn{3}{c}{8.0 (all 3 shapes)} & 99 & 100 & 90 & 91 & 89 & 68.7 & -- \\
\midrule
GPT-GEAR & 15 & 80 & 95 & 100 & 40 & 65 & 100 & 100 & 100 & 100 & 100 & 100 & 55 & 79.39 & 80.77 \\
TacTalent & 55 & 100 & 100 & 90 & 60 & 40 & 90 & 70 & 100 & 100 & 100 & 100 & 60 & 84.70 & 81.92 \\
\rowcolor{gray!12}
\textbf{TouchICL} & 85 & 95 & 100 & 100 & 95 & 90 & 80 & 100 & 100 & 100 & 100 & 100 & 70 & \textbf{94.09} & \textbf{93.46} \\
\bottomrule\end{tabularx}
\end{table*}

\noindent\textbf{UniVTAC.}
TouchICL achieves \textbf{96.25\%} mean success, with the largest
gains over TacTalent on inclined tube insertion (75\% to 90\%)
and key extraction (90\% to 100\%).
ARG enables finer motion near contact, but once a part binds,
smaller steps in the same direction can sustain the load.
In Figure~\ref{fig:method} (R2), the tactile monitor interrupts
the chunk when the key binds. The retrieved skill guides the
robot to reverse the turn slightly, relieving torque before
pulling the key free.

\noindent\textbf{OpenViTac.}
The most substantial improvements over TacTalent are observed in block insertion tasks, where the success rate increases from 60\% to 95\% on Insert Block v1 and from 40\% to 90\% on the cube variant of Insert Block v2.
Insertion tasks often require multiple attempts to achieve precise alignment, making it crucial to identify erroneous contact patterns and promptly adjust subsequent actions.
Through tactile skills, TouchICL detects abnormal contact states, corrects misalignment, and retries insertion, improving robustness in precision manipulation.

\noindent\textbf{TacMind.}
The performance gains over TacTalent primarily stem from dynamic manipulation tasks, with the average success rate increasing from 43.18\% to 57.73\% across 11 dynamic tasks.
These results suggest that our Adaptive Reasoning Granularity is particularly beneficial for dynamic manipulation, where both timely responses and precise control are essential.
For instance, TouchICL can leverage coarse-grained actions to rapidly approach a moving object while switching to fine-grained actions during contact-critical phases such as insertion.

\noindent\textbf{Efficiency Analysis.}
Beyond manipulation performance, TouchICL also demonstrates substantial advantages in inference efficiency.
As shown in Table~\ref{tab:efficiency_analysis}, TouchICL achieves the lowest computational cost across all six metrics on TacMind.
\begin{table*}[!t]
    \centering
    \caption{\textbf{TacMind efficiency.} Means cover matched scenarios across all methods. Demo and Tokens denote demonstration and total tokens in thousands.}
    \label{tab:efficiency_analysis}
\experimentstyle
\begin{tabularx}{\linewidth}{@{}l*{6}{Y}@{}}
\toprule
Method & Demo (K)$\downarrow$ & Calls$\downarrow$ & Steps$\downarrow$ & Time (s)$\downarrow$ & Tokens (K)$\downarrow$ & Cost (\$)$\downarrow$ \\
\midrule
GPT-GEAR~\citep{zhou2026large} & 73.84 & 16.51 & 330.62 & 469.94 & 1,380.83 & 2.05 \\
TacTalent~\citep{yang2026gpt} & 34.04 & 36.82 & 172.29 & 737.42 & 1,588.21 & 2.67 \\
\rowcolor{gray!12}
\textbf{TouchICL} & \textbf{26.59} & \textbf{13.68} & \textbf{159.07} & \textbf{316.75} & \textbf{624.84} & \textbf{1.06} \\
\bottomrule
\end{tabularx}
\end{table*}
Compared with TacTalent, TouchICL reduces demonstration tokens by 21.9\% and VLM calls by 62.8\%, resulting in a 57.0\% reduction in episode time and a 60.7\% reduction in total token consumption.
Even compared with GPT-GEAR, TouchICL reduces episode time and total token consumption by 32.6\% and 54.7\%, respectively.
These efficiency gains are consistent with the complementary roles of CCC and ARG, where CCC compresses the demonstration context by preserving contact-critical events, while ARG reduces redundant VLM queries by adapting action granularity to execution demands.
Consequently, TouchICL improves manipulation success while reducing the estimated cost per episode to \$1.06.

\begin{figure*}[!t]
    \centering
    \includegraphics[width=\textwidth]{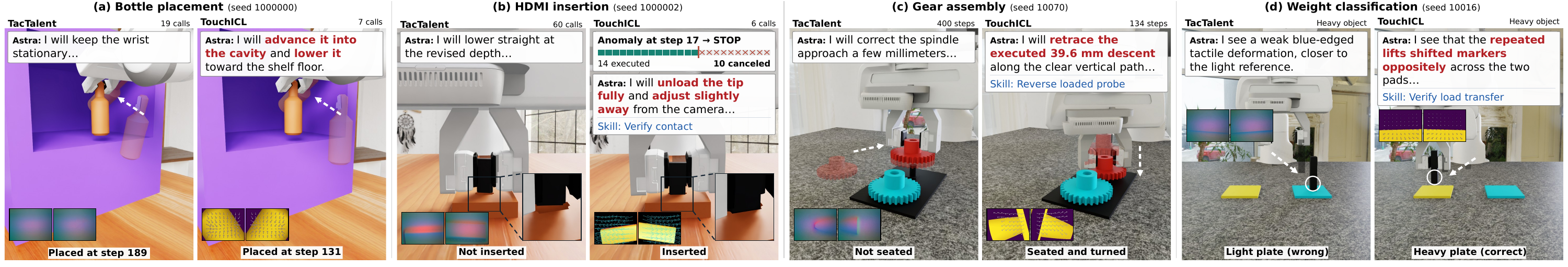}
    \caption{\textbf{Closed-loop manipulation with tactile feedback.}
    Qualitative comparisons under matched random seeds. (a)~Bottle placement with fewer VLM calls. (b)~HDMI insertion with high-frequency tactile interruption. (c)~Gear assembly with tactile recovery skills. (d)~Weight classification via active load verification. Short white dashed arrows show the direction of motion. In (b), dark dashed lines link each contact region to its inset.}
    \label{fig:visualization}
\end{figure*}

\subsection{Qualitative Analysis}
Figure~\ref{fig:visualization} compares TouchICL with TacTalent on four representative tasks from UniVTAC and OpenViTac under matched random seeds.

TouchICL decouples reasoning frequency from execution responsiveness through Adaptive Reasoning Granularity and continuous tactile monitoring.
In bottle placement~(a), coarse-grained actions enable TouchICL to coordinate forward and downward movements, reducing VLM calls from 19 to 7.
During HDMI insertion~(b), TouchICL promptly interrupts an ongoing action chunk upon detecting abnormal contact, enabling timely realignment and successful insertion.
These examples illustrate how TouchICL reduces redundant reasoning while mitigating intra-chunk blindness.

Beyond execution efficiency, TouchICL leverages tactile feedback for recovery and physical reasoning.
In gear assembly~(c), tactile skills enable TouchICL to invoke a rollback skill to resolve jamming and complete assembly in 134 control steps, whereas TacTalent fails after 400 steps.
In weight classification~(d), TouchICL correctly identifies the heavier object by reasoning over temporal changes in fingertip marker displacements during repeated load-transfer probes, whereas TacTalent misinterprets weak deformation as evidence of a lighter object.
These observations highlight the importance of leveraging tactile dynamics for both corrective action generation and physical property inference.

\subsection{Ablation Study}

We conduct controlled ablations on 12 tasks (four per benchmark, ten matched seeds each) to dissect how TouchICL's three physical roles govern accuracy, efficiency, cross-module synergy, and skill evolution.

\noindent\textbf{Ablation on framework components.}
Table~\ref{tab:component_ablation} isolates the contributions of CCC, ARG, and the frozen tactile skill library ($\mathcal{C}_{\mathrm{skill}}$).
Even under TacTalent's native controller, replacing its sampling with CCC cuts demonstration length by 11.1\% while reducing total episode tokens by 17.4\% and lifting success rate from 64.17\% to 68.33\%.
Notably, total token savings outpace prompt compression because clearer contact boundaries reduce mid-episode hesitation and retry loops (36.13 to 33.77 calls), compounding per-call savings over the trajectory.
Within TouchICL, removing any component degrades performance, but through distinct mechanisms.
Ablating ARG causes the sharpest drop in both accuracy ($-8.33$~pp, to 75.00\%) and efficiency, whereas enabling ARG under the same demonstration budget cuts VLM calls by 29.7\% and episode tokens by 40.0\%.
This dual gain reflects our core design: fixed uniform strides force a poor compromise---inflating call counts and history noise in free space while remaining too coarse for tight alignment---whereas coarse-to-fine scheduling simultaneously eliminates redundant free-space queries and concentrates precision at contact.
Meanwhile, ablating $\mathcal{C}_{\mathrm{skill}}$ drops success rate by 6.67~pp (to 76.67\%) while saving only 3.5\% in episode tokens, confirming that on-demand retrieval via a compact catalog delivers substantial reliability gains without bloating nominal prompts.

\begin{table}[!ht]
    \centering
    \caption{\textbf{Component ablations on 12 tasks.} All rows use the same 120 scenarios. Lib.\ denotes the frozen tactile skill library ($\mathcal{C}_{\mathrm{skill}}$). Dashes indicate inapplicable components. Demo and Tokens denote demonstration and episode tokens in thousands.}
    \label{tab:component_ablation}
    \experimentstyle
    \setlength{\tabcolsep}{1.85pt}
    \renewcommand{\arraystretch}{1.12}
    \begin{tabularx}{\linewidth}{@{}>{\raggedright\arraybackslash}Xcccrrrr@{}}
    \toprule
    Policy & CCC & ARG & Lib. & SR (\%)$\uparrow$ & Demo$\downarrow$ & Calls$\downarrow$ & Tokens$\downarrow$ \\
    \midrule
    TacTalent & \ding{55} & -- & -- & 64.17 & 31.15 & 36.13 & 1,530.83 \\
              & \ding{51} & -- & -- & 68.33 & 27.68 & 33.77 & 1,263.83 \\
    \midrule
    TouchICL & \ding{55} & \ding{51} & \ding{51} & 79.17 & 31.13 & 14.68 & 744.37 \\
             & \ding{51} & \ding{55} & \ding{51} & 75.00 & \textbf{27.66} & 20.69 & 1,192.47 \\
             & \ding{51} & \ding{51} & \ding{55} & 76.67 & \textbf{27.66} & \textbf{13.55} & \textbf{690.60} \\
    \rowcolor{gray!12}
    \textbf{Full} & \ding{51} & \ding{51} & \ding{51} & \textbf{83.33} & \textbf{27.66} & 14.55 & 715.41 \\
    \bottomrule
    \end{tabularx}
\end{table}

\noindent\textbf{Ablation on tactile-guided context construction.}
Table~\ref{tab:selection_ablation} isolates demonstration selection under a matched budget ($\sim$27.5K tokens) with TacTalent's controller.
CCC without touch matches uniform sampling in contact-event recall (39.02\%) yet raises success rate from 61.67\% to 66.67\%, indicating that proprioceptive and visual variations capture macroscopic kinematic inflection points better than fixed time grids.
Incorporating tactile deformation and shear cues, however, drives a decisive jump in event recall to 53.66\% (+14.63~pp) and yields the highest success rate (68.33\%).
In empty-can selection, for instance, uniform sampling captures gripper closure while CCC without touch captures lift-off; only full CCC preserves both events per can, capturing the exact transfer of load from the table to the fingertips.
Because critical contact transitions often occur under visual occlusion with negligible macroscopic arm motion, tactile signals are indispensable for locating physical phase boundaries that visual or kinematic heuristics systematically miss.

\begin{table}[!ht]
    \centering
    \caption{\textbf{Demonstration selection with TacTalent control.}
    SR covers 120 matched scenarios across 12 tasks. Recall measures the fraction of 41 annotated events covered by the selected action intervals in 11 UniVTAC and OpenViTac demonstrations.}
    \label{tab:selection_ablation}
    \experimentstyle
    \setlength{\tabcolsep}{1.85pt}
    \renewcommand{\arraystretch}{1.12}
    \begin{tabularx}{\linewidth}{@{}>{\raggedright\arraybackslash}Xccrrr@{}}
    \toprule
    Selector & \makecell{Tactile-\\aware} & \makecell{Budget-\\matched} & \makecell[r]{Demo\\(K)$\downarrow$} & \makecell[r]{Recall\\(\%)$\uparrow$} & \makecell[r]{SR\\(\%)$\uparrow$} \\
    \midrule
    TacTalent & \ding{55} & \ding{55} & 31.15 & 31.71 & 64.17 \\
    Uniform & \ding{55} & \ding{51} & 27.55 & 39.02 & 61.67 \\
    CCC w/o touch & \ding{55} & \ding{51} & \textbf{27.47} & 39.02 & 66.67 \\
    \rowcolor{gray!12}
    \textbf{CCC (Ours)} & \ding{51} & \ding{51} & 27.68 & \textbf{53.66} & \textbf{68.33} \\
    \bottomrule
    \end{tabularx}
\end{table}

\noindent\textbf{Ablation on intra-chunk tactile interruption.}
To isolate millisecond-scale physical braking from procedural skill availability, we branch execution from identical physical states upon the first tactile alert, comparing immediate chunk interruption against open-loop continuation while granting both branches identical proactive access to $\mathcal{C}_{\mathrm{skill}}$ (Table~\ref{tab:tactile_interruption}).
Immediate braking raises task success by 6.86~pp (from 68.00\% to 74.86\%) by arresting in-hand slip right at anomaly onset: within 200\,ms of the alert, it halves peak object translation relative to the gripper (3.37 to 1.67\,mm) and cuts peak rotation by 58.6\% (4.38$^\circ$ to 1.81$^\circ$).
Although interrupting and reassessing incurs roughly two additional VLM calls (+32.3\% post-alert tokens), this overhead is strictly localized to anomalous events, trading modest deliberation cost for physical recoverability.

Crucially, this gap reveals that high-level tactile skills alone cannot compensate for intra-chunk blindness: contact disturbances compound nonlinearly on a sub-second timescale, rapidly eroding grasp registration and pushing the object out of a recoverable state.
In an OpenViTac insertion trial, letting the chunk continue allows an incipient $0.41^\circ$ tilt to escalate to $19.51^\circ$ within 200\,ms, causing subsequent regrasping to fail.
In contrast, immediate braking caps rotation at $0.57^\circ$, preserving grip alignment so that \texttt{realign\_at\_contact} can cleanly complete insertion.
Together, these results confirm that local interruption and deliberative skills are strictly complementary, as the high-frequency reflex freezes contact degradation in time to preserve a recoverable basin for VLM-guided recovery.

\begin{table}[!ht]
    \centering
    \caption{\textbf{Tactile interruption on state-matched replays.}
    Shift and rotation measure peak object displacement relative to the gripper within 200\,ms of the alert; calls and tokens cover the remainder of the episode.}
    \label{tab:tactile_interruption}
    \experimentstyle
    \setlength{\tabcolsep}{1.2pt}
    \renewcommand{\arraystretch}{1.12}
    \begin{tabularx}{\linewidth}{@{}l*{5}{>{\centering\arraybackslash}X}@{}}
    \toprule
    \makecell[l]{Response to\\tactile alert} & \makecell{SR\\(\%)$\uparrow$} & \makecell{Shift\\(mm)$\downarrow$} & \makecell{Rotation\\($^\circ$)$\downarrow$} & Calls$\downarrow$ & \makecell{Tokens\\(K)$\downarrow$} \\
    \midrule
    Continue chunk & 68.00 & 3.37 & 4.38 & \textbf{7.19} & \textbf{371.02} \\
    \rowcolor{gray!12}
    \textbf{Interrupt chunk} & \textbf{74.86} & \textbf{1.67} & \textbf{1.81} & 9.23 & 490.96 \\
    \bottomrule
    \end{tabularx}
\end{table}

\noindent\textbf{Ablation on skill utilization and cross-module synergy.}
Providing a tactile skill library alone does not guarantee that a frozen VLM knows when to invoke it.
On TacMind's rectangular peg insertion (\texttt{recog8}), the skill \texttt{center\_guided\_feed} centers the peg tip along both transverse axes before executing a short insertion attempt under a fixed grip.
Given the exact same skill library, TouchICL without CCC never invokes this skill across ten trials, and the variant without ARG invokes it only three times; both succeed once.
In contrast, full TouchICL proactively invokes the skill in six trials and succeeds in five.
These results indicate that CCC and ARG jointly enable timely skill invocation: contact-aware demonstrations ground the preconditions for corrective action, while finer execution near contact creates the decision window to reassess alignment and intervene.

\begin{figure*}[!t]
    \centering
    \includegraphics[width=\textwidth]{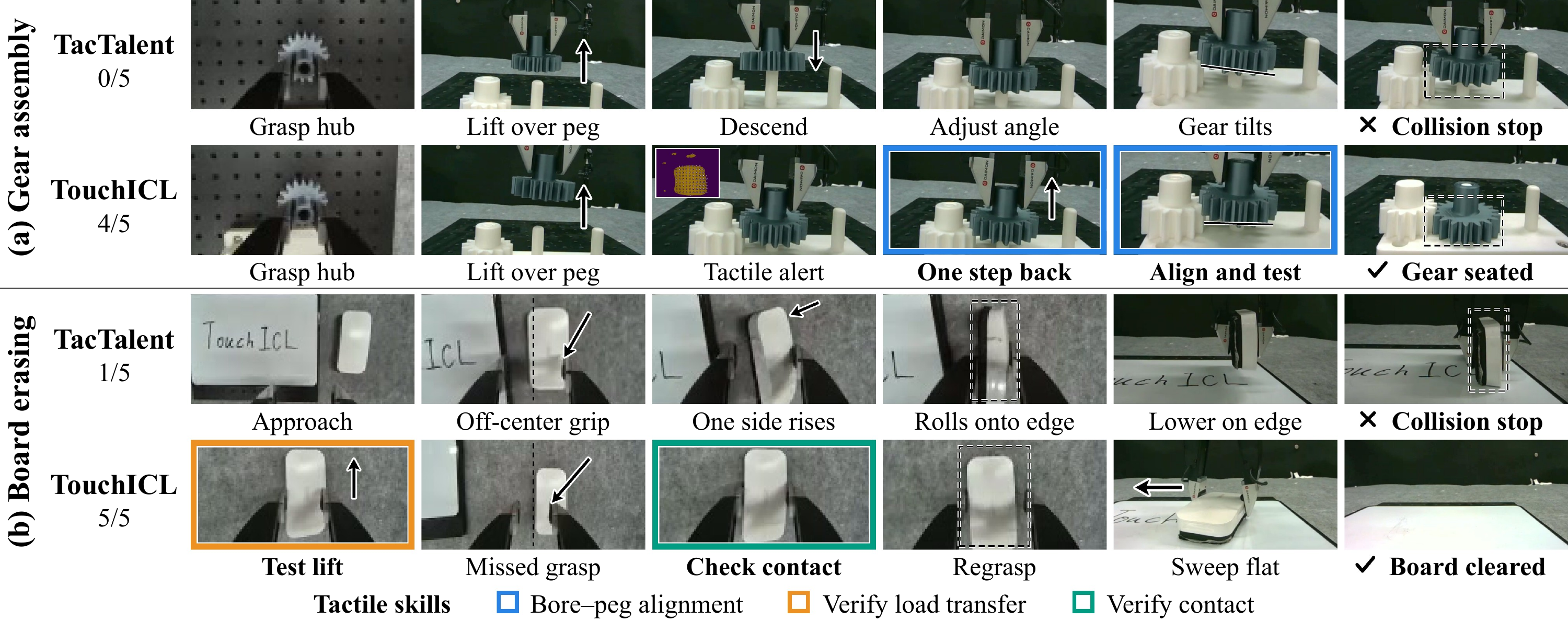}
    \caption{\textbf{Contact recovery on the RealMan robotic arm.} Each row follows one trial. Colored borders mark skill execution. Fractions report successes in five trials.}
    \label{fig:realman_skills}
\end{figure*}

\begin{figure}[!t]
    \centering
    \includegraphics[width=.95\columnwidth]{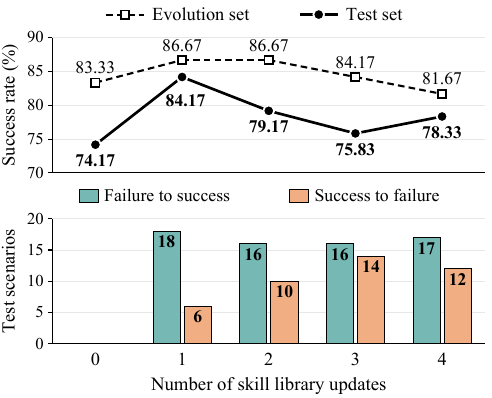}
    \caption{\textbf{Tactile skill evolution.} Lines show success on the evolution and test sets (120 scenarios each). Bars count test outcomes that change relative to the initial library at update~0.}
    \label{fig:skill-evolution}
\end{figure}

\begin{samepage}
\noindent\textbf{Analysis of cross-trial skill evolution.}
We evolve the skill library on 120 scenarios and evaluate each frozen snapshot on 120 test scenarios unseen during evolution (Figure~\ref{fig:skill-evolution}).
The first update raises test success from 74.17\% to 84.17\%, with TacMind accounting for 10 of the 12 net gains.
The second update matches the first on the evolution set (86.67\%) but trails it by five percentage points on the test set.
Test success falls to 75.83\% after three updates and rebounds to 78.33\% after four.
Six of the seven net losses since the first update reflect weaker retention.
The first and final snapshots resolve 18 and 17 of the 31 initial failures, respectively, while regressions double from 6 to 12.\par
\end{samepage}

The first update adds eight skills, including one for aligning keyed plugs.
On TacMind's moving HDMI fixture, success rises from 5/10 to 9/10 after one update and 10/10 after four.
The VLM proactively selects plug alignment in every trial at both snapshots, with no tactile alerts.
On UniVTAC's stationary HDMI fixture, both snapshots invoke the same skill at step zero in all ten trials.
Here the final revision calls for a separate entry test of at most 1\,mm.
Traces show repeated cycles of inspection, probing, and withdrawal.
From the first to the final update, mean alignment chunks per trial rise from 8.6 to 26.5 and success drops from 6/10 to 2/10.
All eight final failures exhaust the step budget.
These trajectories suggest that retaining prior successes requires a clear criterion for ending alignment checks and committing to insertion.

\subsection{Real-World Manipulation}
\noindent\textbf{Overall Performance.}
TouchICL succeeds in 17/20 trials (\textbf{85\%}) and TacTalent in 9/20 (45\%) on the RealMan robotic arm. Gear assembly and board erasing each account for four additional successes (Table~\ref{tab:real_tasks}).

\begin{table}[!t]
    \centering
    \caption{\textbf{Task success on the RealMan robotic arm (\%).} We report five trials per method and task.}
    \label{tab:real_tasks}
    \experimentstyle\setlength{\tabcolsep}{4pt}
    \renewcommand{\arraystretch}{1.14}
    \begin{tabularx}{\linewidth}{@{}>{\raggedright\arraybackslash}Xrrr@{}}
    \toprule
    Task & TacTalent & TouchICL & $\Delta$ (pp) \\
    \midrule
    Gear assembly & 0 & \textbf{80} & $+80$ \\
    Key unlocking & \textbf{100} & 80 & $-20$ \\
    Board erasing & 20 & \textbf{100} & $+80$ \\
    Plate wiping & 60 & \textbf{80} & $+20$ \\
    \midrule
    \rowcolor{gray!12}
    \textbf{Task mean} & 45 & \textbf{85} & $+40$ \\
    \bottomrule
    \end{tabularx}
    \par\smallskip
    \raggedright\footnotesize

\end{table}

\Needspace{3\baselineskip}
In Figure~\ref{fig:realman_skills}a, the peg guides the gear during correction. TouchICL backs off one step without releasing the hub, then adjusts the tilt and tests meshing. In Figure~\ref{fig:realman_skills}b, TacTalent's off-center grasp tips the eraser onto its edge. When a test lift leaves the eraser on the table, TouchICL checks contact and regrasps it flat.

\section{Conclusion}
\label{sec:conclusion}

We presented \textbf{TouchICL}, a training-free robotic in-context learning framework that organizes tactile experience by its physical roles: contact-aware demonstration segmentation (CCC), adaptive coarse-to-fine action granularity (ARG), and local high-frequency tactile interruption paired with a self-evolving tactile skill library ($\mathcal{C}_{\mathrm{skill}}$).
Evaluated on GPT-6 Astra across 49 simulation tasks and four real-world contact-rich tasks, TouchICL improves manipulation success while substantially reducing inference time and token consumption without updating model weights.
These results indicate that even as foundation models advance in visuo-tactile perception, reliable physical deployment still depends on structured interfaces that bridge discrete, chunk-based reasoning with continuous contact dynamics.
Extending this framework with validation-gated skill evolution and broader cross-embodiment evaluation remains a promising direction for future work.

\Needspace{10\baselineskip}
\section*{AI Use Statement}
The research ideas, methodological design, experimental protocols, and scientific analysis in this paper were conceived and conducted by the authors.
Large language models (Gemini and GPT) were used to assist with language polishing and stylistic refinement of the manuscript, while Codex Astra 6.3 Ultra was used for code review and coding assistance during implementation.
All AI-assisted text and code were carefully inspected, verified, and confirmed by the authors, who remain fully responsible for the entire content of this work.

\section*{Impact Statement}
This paper advances training-free robotic manipulation by improving the efficiency and reliability of foundation models in contact-rich tasks such as precision assembly and delicate object handling.
Because physical manipulation directly interacts with the real world, operational safety warrants careful consideration: a missed contact anomaly, delayed interruption, or inappropriate tactile skill could damage objects, hardware, or pose risks to nearby people.
Our simulation and laboratory evaluations do not certify safety in unconstrained human environments.
Before real-world deployment, tactile skills and interruption thresholds should be validated on the target hardware under supervised conditions with appropriate force safeguards, particularly after any updates to the tactile skill library.

\FloatBarrier
\renewcommand{\bibfont}{\fontsize{10.5}{12.8}\selectfont}
\setlength{\bibsep}{10pt plus 1pt minus 1pt}
\bibliographystyle{plainnat}
\bibliography{references}

\clearpage
\appendix
\onecolumn
\setlength{\parskip}{6pt plus 1pt minus 1pt}
% Appendix only. Uses the manuscript's xcolor, array and booktabs packages.
\definecolor{AppInk}{HTML}{264D57}
\definecolor{AppLine}{HTML}{97B1B5}
\definecolor{AppWash}{HTML}{F6F9F9}
\definecolor{AppBand}{HTML}{EAF1F1}
\definecolor{AppRule}{HTML}{CAD9DA}
\newcommand{\appHead}[1]{\textbf{#1}}
\newcommand{\appCode}[1]{{\normalfont\ttfamily #1}}
\newcommand{\appField}[1]{{\normalfont\bfseries\color{AppInk}#1}}
\newcommand{\appTable}{%
  \small
  \setlength{\tabcolsep}{4pt}%
  \setlength{\aboverulesep}{2.2pt}%
  \setlength{\belowrulesep}{2.2pt}%
  \renewcommand{\arraystretch}{1.19}}
\newcommand{\appThinRule}{%
  \noalign{\vskip 3.2pt{\color{AppRule}\hrule height .32pt}\vskip 3.2pt}}
\newcommand{\appGroup}[2]{%
  \rowcolor{AppBand}[4pt][0pt]\multicolumn{#1}{@{\hspace{4pt}}l@{}}{\rule[-3pt]{0pt}{12pt}\appField{#2}}\\}
% Keep each excerpt together and leave code and paragraph IDs upright.
\newsavebox{\appFrameBody}
\newenvironment{appFrame}[1][white]{%
  \par\addvspace{3pt}\noindent
  \def\appFill{#1}\setlength{\fboxrule}{.45pt}\setlength{\fboxsep}{6pt}%
  \begin{lrbox}{\appFrameBody}%
  \begin{minipage}{\dimexpr\linewidth-2\fboxsep-2\fboxrule\relax}%
  \setlength{\parindent}{0pt}\setlength{\parskip}{0pt}%
  \emergencystretch=1.5em\relax
}{%
  \end{minipage}\end{lrbox}%
  \fcolorbox{AppLine}{\appFill}{\usebox{\appFrameBody}}\par}
\newenvironment{appPrompt}{%
  \begin{appFrame}[AppWash]\fontsize{9.4}{11.2}\selectfont\itshape
  \setlength{\parskip}{3.5pt}%
}{\end{appFrame}}
\newcommand{\promptID}[1]{%
  \par\hangindent=2.25em\hangafter=1\noindent
  \makebox[2.25em][l]{\appField{#1}}%
  \ignorespaces}
\newcommand{\appDivider}{%
  \par\vspace{3pt}{\color{AppRule}\hrule height .4pt}\vspace{3pt}}
\newenvironment{skillRecord}[2]{%
  \begin{appFrame}\fontsize{9.2}{10.85}\selectfont
  \textbf{#1}\hfill{\footnotesize\color{AppInk}\appCode{#2}}\appDivider
  \itshape\setlength{\parskip}{2pt}%
}{\end{appFrame}}
\newcommand{\recordKey}[1]{%
  \par\noindent{\normalfont\footnotesize\ttfamily\color{AppInk}#1}\enspace\ignorespaces}
\newenvironment{appTrace}[1]{%
  \begin{appFrame}\small\appField{#1}\enspace\ignorespaces
}{\end{appFrame}}
\newcommand{\traceMeta}[3]{%
  \appDivider\textbf{Selected skill.}\enspace\appCode{#1}%
  \hfill\textbf{Motion.}\enspace\appCode{#2}, #3\par\smallskip}
\newcommand{\traceNote}[1]{\textbf{Execution note.}\enspace\textit{#1}\par}
\newcommand{\traceRows}[1]{%
  \par\smallskip{\footnotesize\ttfamily #1\par}\smallskip}
\newcommand{\appDash}{\textnormal{\color{gray}--}}

\section{Implementation Details}
\label{app:implementation}

\subsection{Contact-aware context construction}
\label{app:ccc}

We process each demonstration independently. The VLM and the local monitor use different temporal resolutions. The VLM receives endpoint observations and the intervening action sequence for each selected interval. The local monitor can still access consecutive sensor frames in the original recording, including frames omitted from the VLM context.

\paragraph{Feature construction.}
For each finger, we compute the spatial $q=0.95$ quantile of two signals from the unannotated grayscale depth maps. The first measures absolute change from the initial frame, scaled by $1/255$. The second measures the magnitude of adjacent-frame Farneb\"ack optical flow, initialized to zero.
The state group contains the arm state and the first gripper coordinate. Each camera contributes an $8\times8$ grayscale thumbnail scaled to $[0,1]$.

For a scalar channel $v$, we discard nonfinite or nearly constant channels (range $\leq 10^{-8}$) and use $(v_i-v_0)/(\max_j v_j-\min_j v_j)$ for the rest. We count active dimensions after filtering and apply Eq.~\eqref{eq:touchicl_weighted_features} with weights $(1,1,0.1)$ for state, touch, and vision. We append normalized time only for the Gaussian kernel ($\sigma=0.15$). This keeps elapsed time from contributing to the feature variation $\delta_i$ during a stationary hold.

\paragraph{Coverage samples.}
We map up to 256 equally spaced time targets to the first frames at or after those times and add up to 256 frames with the largest $\delta_i$. We sort and deduplicate this union $U$. Each sample represents the duration between adjacent temporal midpoints, clipped at the demonstration boundaries. We assign each change $\delta_j$ to the first sample at or after $j$. Normalizing duration and accumulated variation separately gives two distributions that each contribute half of $\omega_i$ in Eq.~\eqref{eq:touchicl_coverage}. All frames remain eligible as endpoints.

\begin{algorithm}[H]
\caption{Greedy endpoint proposal and cost-aware interval selection for one demonstration}
\label{alg:app_selection}
\renewcommand{\baselinestretch}{1.065}\normalsize
\begin{algorithmic}[1]
\REQUIRE Kernel $K$, weights $\omega$, frame indices $I$, interval cost $\widehat c$, gain cutoff $\epsilon=0.015$, retention $\rho=0.95$
\STATE Define $F(E)=\sum_{i\in U}\omega_i\max_{j\in E}K_{ij}$ with $F(\emptyset)=0$. Initialize $E\gets\emptyset$.
\WHILE{at least two unused frames remain}
  \STATE Choose $a\in I\setminus E$ maximizing $F(E\cup\{a\})$.
  \STATE Choose $b\in I\setminus(E\cup\{a\})$ maximizing $F(E\cup\{a,b\})$.
  \IF{$E\ne\emptyset$ and $F(E\cup\{a,b\})-F(E)\leq\epsilon$}
    \STATE \textbf{break}
  \ENDIF
  \STATE $E\gets E\cup\{a,b\}$
\ENDWHILE
\STATE Sort $E$ chronologically as $e_1,\ldots,e_{2k}$. Set $S_0\gets\{(e_{2j-1},e_{2j})\}_{j=1}^{k}$ and $S\gets\emptyset$.
\WHILE{$G(S)<\rho G(S_0)$}
  \STATE Consider every pair $a,b\in E$, $a<b$, whose interior is disjoint from the intervals in $S$.
  \STATE Choose the pair $e$ with the greatest positive marginal coverage per unit cost by Eq.~\eqref{eq:touchicl_selection}.
  \IF{no such pair exists}
    \STATE \textbf{return} $S_0$
  \ENDIF
  \STATE $S\gets S\cup\{e\}$
\ENDWHILE
\STATE \textbf{return} $S$ if $\sum_{e\in S}\widehat c(e)<\sum_{e\in S_0}\widehat c(e)$, otherwise $S_0$.
\end{algorithmic}
\end{algorithm}

\paragraph{Cost estimate.}
We charge each interval $(a,b)$ for its endpoint images, serialized endpoint states, formatting, and time-indexed entries for $a<i\leq b$. Prefix sums make the last term a single subtraction. Thus two intervals with similar endpoint coverage can have different costs if one contains a long motion sequence.

\clearpage
\subsection{Adaptive reasoning granularity and action interface}
\label{app:arg}

The VLM chooses a mode and a horizon $1\leq H_t\leq30$ at each call. A row $(\Delta p,\Delta r,g)$ updates the requested target by $p'\!=p+\Delta p$ and $R'\!=\exp([\Delta r]_\times)R$. We accumulate increments from the observed initial hand pose. The absolute opening $g\in[0,1]$ runs from closed to open. Shorter chunks bring earlier feedback and smaller increments refine spatial precision.

\begin{table}[H]
\centering
\caption{Simulation controller settings shared by \emph{coarse}, \emph{fine}, and \emph{skill} modes. The last column gives the fingertip depth range used for visualization.}
\label{tab:app_controls}
\appTable
\begin{tabular*}{\linewidth}{@{\extracolsep{\fill}}lcccc@{}}
\toprule
\appHead{Benchmark} & \appHead{$\|\Delta p\|_2$ limit} & \appHead{$\|\Delta r\|_2$ limit} & \appHead{IK joint jump limit} & \appHead{Depth range} \\
\midrule
UniVTAC & 0.03 m & 0.15 rad & 0.15 rad & 27--34 mm \\
OpenViTac & 0.03 m & 0.15 rad & 0.15 rad & 27--34 mm \\
TacMind & 0.09 m & 0.45 rad & 0.45 rad & 24--29 mm \\
\bottomrule
\end{tabular*}
\end{table}

\subsection{Local tactile monitoring and interruption}
\label{app:monitor}

\paragraph{Window construction.}
We compare live windows of $w\in\{3,12,30\}$ steps with recorded windows of lengths $\{1,3,6,\allowbreak 12,20,30\}$. We index full demonstrations and split at missing steps. Windows never cross recording boundaries. Matching by displacement accommodates different execution speeds.

\paragraph{Two measurements.}
For each finger, we track corners in regions of high deformation identified by frozen DINOv3 features. We retain Lucas--Kanade tracks with forward--backward error below one pixel. The tangential channel independently matches markers by their rest coordinates. Each channel requires at least five valid matches and reports the coordinatewise median displacement.

\paragraph{Reference retrieval.}
For a query $m=(p,r,g,\Delta g)$, we express relative translation $p$ in millimeters and relative rotation $r$ in degrees in the starting hand frame. Here $g$ is the final opening. We divide coordinate differences by $1+0.35\|p\|_2$ for translation, $2+0.35\|r\|_2$ for rotation, 0.12 for $g$, and 0.04 for $\Delta g$. We retain the nearest 20 candidates with scaled Euclidean distance $d\leq1$. When head views are available, we rerank by $d+\mathrm{MAE}(I_{\rm live},I_{\rm demo})/0.05$ using center crops of the initial RGB views scaled to $[0,1]$. Each channel keeps up to five references. A finger requires at least three valid references for that channel.

\begin{algorithm}[H]
\caption{Local check during nominal execution and handoff to the controller}
\label{alg:app_monitor}
\renewcommand{\baselinestretch}{1.065}\normalsize
\begin{algorithmic}[1]
\REQUIRE Planned chunk, measured poses and fingertip streams, depth and tangential reference banks
\FOR{each executed control step $t$}
  \STATE Update the holding estimate from the opening command and observation (deadband 0.02).
  \STATE Unless eligible and holding in \texttt{FINE}, reset history and \textbf{continue}. Skip checks during cooldown.
  \FOR{each available live window $w$}
    \STATE Retrieve references separately for depth flow and marker displacement.
    \STATE Compute $R_{t,w}$ by Eq.~\eqref{eq:touchicl_anomaly} with margins $(0.75,1.5)$ pixels and $\eta_c=4$.
    \STATE Increment the counter for $w$ if a valid score exceeds 1. Otherwise reset that counter.
  \ENDFOR
  \IF{interruption is enabled, the hand is holding, a suffix remains, and some counter reaches two}
    \STATE Brake, discard the suffix, and return the executed prefix, warning, and updated observation.
    \STATE Require skill selection if the episode is still active. End the current chunk.
  \ENDIF
\ENDFOR
\end{algorithmic}
\end{algorithm}

An interruption requires consecutive exceedances at the same window length. A cut protects the next two \texttt{FINE} chunks. Skill execution always suppresses cuts.

\clearpage
\section{Tactile Skill Library}
\label{app:library}

\subsection{Initial library used in the main evaluation}
\label{app:catalog}

All 49 simulation tasks share the same 12 human-derived skills. We denote this initial snapshot of the tactile skill library $\mathcal{C}_{\mathrm{skill}}$ by $\mathcal{L}_0$. It remains fixed for the main evaluation and serves as the starting point for the four updates in Figure~\ref{fig:skill-evolution}.

\paragraph{Terminology.}
The controller uses \texttt{RECOVER} for \emph{skill} mode, \texttt{select\_recovery\_skill} to query the tactile skill library, and \texttt{recovery\_state} to track the active skill. These identifiers cover both proactive probing and reactive recovery. The editor refers to the same library as the \emph{recovery skill library}.

\begin{table}[H]
\centering
\caption{Initial selection catalog $\mathcal{L}_0$ shared by all three simulation benchmarks. The descriptions are the strings supplied to the controller. Only the selected entry returns its procedure and exit criteria.}
\label{tab:app_catalog}
\begingroup
\fontsize{9.5}{11.4}\selectfont
\setlength{\tabcolsep}{4pt}
\begin{tabularx}{\linewidth}{@{}>{\ttfamily\small\color{AppInk}}l>{\raggedright\arraybackslash}X@{}}
\toprule
\multicolumn{1}{@{}l}{\appHead{Skill identifier}} & \appHead{Applicability condition} (\texttt{select\_when}) \\
\midrule
bounded\_alignment\_search & At a shallow entrance the grasp and orientation appear stable. Axial progress is small, lateral alignment is uncertain, contact deformation is low or steady, and there is visible room to translate across the entrance. \\ \appThinRule
center\_guided\_feed & A long rigid shaft is about to enter a close guide with uncertain centering, or enters under rising bilateral shear. Select early while the rim is visible, even before a warning. A shortening finger-to-rim gap can mean slip. \\ \appThinRule
preserve\_engagement & After a warning, a feature on the object visibly advances against the fixture and the grasp remains registered. For a guided shaft with rising shear and uncertain advance, prefer center\_guided\_feed. \\ \appThinRule
realign\_at\_contact & The held object appears secure, but its tip is offset at the entrance or the measured advance stalls with one-sided loading. \\ \appThinRule
realign\_extraction & During intended extraction the part fails to follow outward motion under sustained load, or it tilts while still constrained. \\ \appThinRule
regrasp\_after\_empty\_test\_lift & The hand moves away while the object stays supported and contact recedes on both pads. \\ \appThinRule
rollback\_loaded\_probe & A short attempted translation increases contact deformation while the object makes little visible progress relative to its constraint. The grasp still appears stable. \\ \appThinRule
stabilize\_slipping\_grasp & The object moves relative to the fingers during transport or manipulation, and tactile contact migrates in a way the intended motion does not explain. \\ \appThinRule
unload\_rotation & During a turn the object stalls or shifts, or shear changes sharply on both fingertips relative to the preceding free turn. Steady asymmetry alone does not establish a stop. \\ \appThinRule
verify\_contact & The part appears held but initial loading and a partly hidden contact leave its motion unclear. During withdrawal preserve any outward travel while checking. \\ \appThinRule
verify\_load\_transfer & The next decision depends on relative weight or carried load, or support makes the fingertip reading ambiguous. \\ \appThinRule
verify\_motion\_phase & The next planned phase changes translation or rotation direction while the object is still constrained, and a warning or changing contact leaves readiness for that transition uncertain. \\
\bottomrule
\end{tabularx}
\endgroup
\end{table}

\paragraph{Selecting a skill.}
The controller sees each identifier and its \texttt{select\_when} condition before requesting the procedure. For example, contact with a supported can leaves its weight uncertain. The controller can request a load-transfer test and use the resulting tactile evidence to choose which can to carry (Appendix~\ref{app:records}).

\clearpage
\begingroup
\setlength{\parskip}{3pt}
\subsection{Examples from the initial library}
\label{app:records}

The following records illustrate three decisions under uncertain contact. A lift tests whether the fingers have taken up the object's weight, a lateral search tests alignment at an entrance, and a small reverse turn tests whether rotation has become constrained.

\begin{skillRecord}{Weigh a held object by transferring its load}{verify\_load\_transfer}
\recordKey{select\_when} The next decision depends on relative weight or carried load, or support makes the fingertip reading ambiguous.\par
\recordKey{procedure} While the object is supported and held, observe both fingertips over several settled frames to estimate ordinary variation. Preserve grip and orientation during a short slow lift. Pause for fresh feedback and verify the object followed the hand and cleared its support. Compare supported, lifting and suspended observations with the same phases of reference grasps. On each pad compare the change from its own settled baseline, including shear direction and contact migration. Grip compression, transient acceleration and unilateral slip can mimic load.\par
\recordKey{exit\_or\_reassess} Use a relative weight judgment when the load-transfer pattern is repeatable and favors one reference beyond settled variation. If retention, clearance or the comparison is ambiguous, keep the judgment uncertain. When safe, lower the object onto support without releasing, observe unloading, and repeat the probe once. If evidence remains weak, report uncertainty rather than treating weak shear alone as light weight.\par
\end{skillRecord}

\begin{skillRecord}{Search across the entry plane under light contact}{bounded\_alignment\_search}
\recordKey{select\_when} At a shallow entrance the grasp and orientation appear stable. Axial progress is small, lateral alignment is uncertain, contact deformation is low or steady, and there is visible room to translate across the entrance.\par
\recordKey{procedure} From the measured pose sweep a small untried offset in the entrance plane with almost no axial pressure, then make a short axial probe. Keep grip and orientation fixed throughout the sweep. Check each action row has the opening in the last field and no unintended rotation. End for feedback. Compare the part's shoulder with the rim and inspect both pads. If still shallow and lightly loaded, try another nearby offset within visible clearance from the reached pose. Omit routine withdrawal.\par
\recordKey{exit\_or\_reassess} At the first sign of entry with stable contact, stop lateral search and feed along the engaged axis. If deformation builds without progress, registration changes, clearance disappears or nearby offsets yield no gain, stop probing and reassess. Track positions already tried.\par
\end{skillRecord}

\begin{skillRecord}{Unload a constrained rotation}{unload\_rotation}
\recordKey{select\_when} During a turn the object stalls or shifts, or shear changes sharply on both fingertips relative to the preceding free turn. Steady asymmetry alone does not establish a stop.\par
\recordKey{procedure} Stop turning into the constraint. With the object retained and aligned, hold position and grip fixed and reverse a small part of the last twist about the same axis. Compare both pads with the last lower-load turn. If reversal relieves opposed shear without slip, unwind another small increment only as needed. Do not seek zero marker displacement. Once shear subsides, try a short straight withdrawal at fixed orientation and opening.\par
\recordKey{exit\_or\_reassess} Initial shear can be load transfer. If motion is obscured but the grasp stays registered, keep the gained height and make one smaller outward test at the same orientation and opening if clear. When shear settles and the part follows, continue straight. If loading keeps rising without object travel or the grip shifts, stop and unload only the latest resisted increment. Avoid reseating on uncertain visual evidence.\par
\end{skillRecord}

\subsection{Selection, reassessment, and offline updates}
\label{app:skill_updates}

\paragraph{Within an episode.}
The controller may select a skill proactively up to twice per episode. A nonterminal tactile warning requires skill selection without spending this allowance. After each skill chunk, the controller compares the executed motion and the new observation with its prediction. New evidence can count as progress even when the object barely moves. Three consecutive assessments without confirmed progress end the skill. The controller must execute two nominal chunks before another voluntary selection.

\paragraph{Between rounds.}
To construct $\mathcal{L}_{r+1}$ from $\mathcal{L}_r$, we select one episode per task, prioritizing failures and sampling a success if all trials succeed. An episode remains eligible even if the controller never requested a skill. Each editor sees the same pre-update library and only its assigned episode. We validate proposal fields, identifiers, length constraints, and evidence indices against the recording. We merge identical edits, discard conflicting edits to the same identifier, and apply the accepted batch together. Appendix~\ref{app:edits} lists the resulting changes.

\clearpage
\endgroup
\begingroup
\setlength{\intextsep}{7pt}
\setlength{\parskip}{4pt}
\subsection{Four successive updates in the skill evolution ablation}
\label{app:edits}

Table~\ref{tab:app_edits} traces the 12 original skills and the eight added in the first update. All 20 identifiers persist through $\mathcal{L}_4$. Later rounds change when to select a skill, how to execute it, or what evidence warrants another attempt. For example, competing edits to \texttt{control\_gravity\_pivot} in updates 2 and 3 were discarded, so the original procedure survived until update 4.

\begin{table}[H]
\centering
\caption{Accepted edits between consecutive library snapshots. Each column compares $\mathcal{L}_r$ with $\mathcal{L}_{r-1}$. \textbf{A} denotes an addition, \textbf{R} a revision, and a dash an unchanged record. The upper group is the complete main-evaluation library.}
\label{tab:app_edits}
\begingroup
\small
\setlength{\tabcolsep}{3pt}
\renewcommand{\arraystretch}{1.03}
\begin{tabularx}{\linewidth}{@{}>{\ttfamily\footnotesize}l X *{4}{>{\color{AppInk}\bfseries}wc{28pt}}@{}}
\toprule
\multicolumn{1}{@{}l}{\raisebox{-6pt}{\appHead{Skill identifier}}} & \raisebox{-6pt}{\appHead{Physical purpose}} & \multicolumn{4}{c@{}}{\appHead{Update}} \\
\cmidrule{3-6}
 & & 1 & 2 & 3 & 4 \\
\midrule
\appGroup{6}{Initial skills in $\mathcal{L}_0$}
bounded\_alignment\_search & Search the entrance plane & \appDash & \appDash & \appDash & \appDash \\
center\_guided\_feed & Center a shaft before insertion & R & R & \appDash & \appDash \\
preserve\_engagement & Maintain an engaged contact & \appDash & \appDash & R & R \\
realign\_at\_contact & Relieve edge loading and realign & R & R & R & R \\
realign\_extraction & Correct a constrained withdrawal & \appDash & \appDash & \appDash & \appDash \\
regrasp\_after\_empty\_test\_lift & Retry a missed grasp & \appDash & \appDash & \appDash & R \\
rollback\_loaded\_probe & Reverse a loaded probe & \appDash & \appDash & \appDash & \appDash \\
stabilize\_slipping\_grasp & Arrest slip within the grasp & \appDash & \appDash & \appDash & \appDash \\
unload\_rotation & Relieve rotational resistance & \appDash & \appDash & R & R \\
verify\_contact & Test contact during motion & \appDash & \appDash & \appDash & \appDash \\
verify\_load\_transfer & Compare lifted and supported loads & R & \appDash & R & \appDash \\
verify\_motion\_phase & Check a change of motion direction & \appDash & \appDash & \appDash & \appDash \\
\midrule
\appGroup{6}{Skills introduced in $\mathcal{L}_1$}
adjust\_gear\_entry & Correct gear centering or tooth phase & A & \appDash & \appDash & R \\
align\_keyed\_plug\_before\_feed & Align a keyed plug & A & \appDash & \appDash & R \\
control\_gravity\_pivot & Pivot a held peg under gravity & A & \appDash & \appDash & R \\
lift\_clear\_before\_crossing & Clear an obstacle before crossing & A & R & \appDash & \appDash \\
register\_key\_before\_feed & Align a key blade with its slot & A & R & R & R \\
resume\_interrupted\_straight\_pull & Maintain grasp across a paused pull & A & \appDash & \appDash & R \\
test\_prong\_entry & Probe three-prong alignment & A & R & R & R \\
verify\_shelf\_depth\_before\_release & Check shelf clearance before release & A & \appDash & \appDash & R \\
\midrule
\multicolumn{2}{@{}l}{New skills} & 8 & 0 & 0 & 0 \\
\multicolumn{2}{@{}l}{Revised skills} & 3 & 5 & 6 & 11 \\
\multicolumn{2}{@{}l}{Library size after the update} & 20 & 20 & 20 & 20 \\
\bottomrule
\end{tabularx}
\endgroup
\end{table}

\paragraph{How the evidence for insertion changed.}
The initial \texttt{realign\_at\_contact} skill calls for unloading a caught edge, correcting the visible offset, and testing whether the part advances while remaining stable in the fingers. In OpenViTac's D-shaped block insertion task, the grasped block can hide the opening. A shrinking gap in the camera view can therefore accompany either genuine entry or a block rocking on the rim.

The first update asks the controller to check both ends of the block's straight edge against the opening. The second adds a way to obtain this view after a repeated stall. The controller lifts the block clear and moves it sideways to expose the entire rim. The third introduces a reference height by resting the base on a flat area of the lid. The fourth compares both endpoints at that height to reduce parallax and limits the next probe to 1--2\,mm. This sequence changes what the controller can verify before committing to a longer feed. On a stalled insertion, this reference can distinguish entry from rocking on the rim. If the opening is occluded but the part is already aligned, the same check can add a lift, a regrasp, and another observation before insertion.

\noindent\textbf{Evaluation.}
The evolution and test sets each contain ten seeds per task for the same 12 tasks, with only the evolution set supplying trials for reflection.
We evaluate all five frozen snapshots under a common controller and matched seeds within each set (Table~\ref{tab:app_edits} compares consecutive snapshots, while Figure~\ref{fig:skill-evolution} compares test outcomes against $\mathcal{L}_0$).
Relative to $\mathcal{L}_0$, the first update ($\mathcal{L}_1$) raises test success by 10.00 percentage points (95\% CI $[2.50, 17.50]$), whereas unconstrained updates through $\mathcal{L}_4$ yield a smaller net gain of 4.17 percentage points (95\% CI $[-2.50, 11.67]$).
Percentile confidence intervals are computed from 10,000 paired bootstrap samples, resampling scenarios within each task and condition.
\par\endgroup

\clearpage
\begingroup
\renewcommand{\appCode}[1]{{\normalfont\fontencoding{T1}\ttfamily\selectfont #1}}
\section{Prompts and Tool Interfaces}
\label{app:prompts}

\subsection{Online controller instructions for UniVTAC}
\label{app:controller}

The full UniVTAC controller prompt follows. We added labels P1--P8 for reference.

\begingroup
\begin{appPrompt}
\fontsize{9.1}{10.8}\selectfont
\rightskip=0pt plus 2.5em
\hyphenpenalty=10000
\setlength{\parskip}{3pt}
\renewcommand{\appCode}[1]{{\normalfont\fontencoding{T1}\ttfamily\fontsize{8.3}{10.6}\selectfont #1}}
\promptID{P1} Control a single Franka Panda arm from RGB, tactile observations, task instruction and proprioception. A tactile warning may interrupt a chunk. After a tactile warning, check the latest observation and measured pose before replanning. Complete the task in as few planning calls as the observations allow. On motion turns call \appCode{act} once. Normally label the chunk COARSE or FINE. You may call \appCode{select\_recovery\_skill} before acting when a library skill can resolve uncertainty or guide a corrective motion, even without a warning. Read the returned skill before issuing its RECOVER actions. After a tactile interruption, select a skill when prompted, then label its motion RECOVER. After each RECOVER chunk, inspect fresh feedback. Continue with the selected skill while recovery is needed, or resume COARSE or FINE motion. Follow the latest \appCode{recovery\_state}. At most two voluntary selections per episode. Warnings always require selection and do not spend that budget. After leaving recovery, execute two normal chunks before another voluntary selection. When \appCode{assess\_previous\_recover} is true, start \appCode{execution\_note} with [PROGRESS], [STALLED] or [UNCERTAIN] for the previous RECOVER outcome and briefly cite visible evidence. Count a new useful observation as progress, but not repeated motion alone. If \appCode{unconfirmed\_streak} is 2 and progress is still unconfirmed, resume COARSE or FINE now and change strategy. Avoid repeating failed corrections. After the episode use the requested review tool. Use fewer steps for COARSE motions such as approach and free-space transport. Use more steps for FINE motions such as precise rotation, alignment, insertion and extraction. Choose the translation and rotation of each step from the current distance, clearance and precision required. End the chunk when the motion needs a different granularity or fresh feedback. Reason internally. In \appCode{execution\_note}, briefly state what this action chunk is intended to do and one observable sign you expect in the next observation if it works. This may be a change or a state that should remain stable. Do not access simulator object poses, rewards, task code or layouts.\par
\promptID{P2} EE means \appCode{panda\_hand}, not fingertip/TCP. EE poses use environment-origin positions with world-aligned axes, meters, and quaternions [w,x,y,z]. Grippers use normalized opening targets: 0 fully closed, 1 fully open. This is position control, not a force command. Reported gripper state is the previous command, not measured aperture or grasp success; judge retention from RGB.\par
\promptID{P3} Each action row has 7 numbers: \appCode{[dx,dy,dz,rx,ry,rz,gripper]}. Use at most six decimal places. \appCode{action\_space=ee\_delta}: \appCode{arm6=[dx,dy,dz,rx,ry,rz]}, world translation in meters and world rotation-vector increments in radians, not Euler angles. Start from the latest observed EE pose; within a chunk accumulate from the previous requested target: \appCode{p\_next=p\_previous+dxyz}, \appCode{q\_next=exp(rotvec)*q\_previous}. Per step, translation norm \appCode{\textless{}=} 0.03m and rotation norm \appCode{\textless{}=} 0.15rad. Return granularity, \appCode{num\_steps}, actions and \appCode{execution\_note}. Provide exactly \appCode{num\_steps} action rows. On later turns, use \appCode{previous\_granularity}. Before planning the next chunk, compare the previous \appCode{execution\_note}'s expectation with the execution receipt and the latest LIVE observation. If the evidence is unclear, treat the outcome as uncertain. Commands run at 60Hz. After a tracking-guard interruption, replan from the latest observation. Tool receipts identify executed steps and discarded suffixes; rejected acts execute zero steps. Small tracking residuals do not prove grasping or completion. Tool images show the current observation after the executed prefix. Continue until the environment ends the episode.\par
\promptID{P4} TRAIN examples are separate trajectories. Learn progression and action scale, then adapt to current RGB; do not blindly replay coordinates or assume matching object layouts. Plans are not evidence of execution or success.\par
\promptID{P5} TRAIN chunks show a starting observation, an action call, an execution receipt, and the immediate ending observation. \appCode{\textless{}TRAJECTORY\_GAP\textgreater{}} marks omitted history, not a continuous displayed transition. Summaries describe recorded execution and stated intent, not proof of task success. \appCode{execution\_note} is retained verbatim as stated intent when a LIVE chunk is compressed. \appCode{OBSERVATION\_END} closes the displayed camera views only; it never means the episode ended. Use the latest LIVE observation for current geometry.\par
\promptID{P6} Before each LIVE EE action, the controller rejects IK solutions with a joint change greater than 0.15 rad from the observed joints or the preceding accepted IK target. A rejected action moves neither the arm nor gripper; the remaining chunk is discarded. Use the receipt to distinguish the executed prefix from rejected actions, and replan with smaller increments or another approach.\par
\promptID{P7} TRAIN and LIVE panels show camera views above the left and right fingertips. Purple is the far limit (34 mm or farther); within range, dark gold to bright yellow means closer (down to 27 mm). Dots mark gel markers at the start of each episode; outlined white arrows show their cumulative motion from that start, magnified 3\texttimes{}. An initially held object can have zero arrows. Use the pattern across both fingers and recent observations to assess contact. Head calibration uses head-image coordinates.\par
\promptID{P8} Head calibration is fixed per episode. TRAIN and \appCode{TEST\_RUNTIME} matrices are separate; a TRAIN call-id prefix identifies its episode when calibrations differ. \appCode{K=intrinsic\_matrix} for the supplied head tile after resizing, before layout offset. \appCode{T=camera\_to\_environment} maps USD camera axes (+X right,+Y up,-Z forward) to the EE environment frame in meters. Project p: \appCode{u=inverse(T)@[p,1]}, \appCode{v=[u.x,-u.y,-u.z]}, \appCode{h=K@v}, \appCode{uv\_head=h.xy/h.z} for \appCode{v.z\textgreater{}0}. Pixels use continuous top-left coordinates; resizing scales them without a pixel-center correction. Head only; not wrist-camera calibration.\par
\end{appPrompt}
\endgroup

\clearpage
\subsection{Message construction and tool arguments}
\label{app:schemas}

\paragraph{Demonstrations and live observations.}
Each clip contains the initial observation, action call, execution receipt, and resulting observation. Gap markers separate noncontiguous clips. The live input adds the task, camera calibration, proprioception, camera and tactile views, execution history, and skill state. The receipt identifies the executed prefix. UniVTAC reports the previous gripper command. Table~\ref{tab:app_controls} gives the motion limits and tactile depth range.

\paragraph{Tool calls.}
The controller uses \appCode{tool\_choice} set to \appCode{required}. The editor must call \appCode{propose\_skill\_edit}. Both disable parallel calls. All three tools are strict functions. Each accepts an object containing exactly the fields listed in Table~\ref{tab:app_tools}.

\begin{appFrame}[AppWash]
\appField{Motion}\quad\appCode{act}\appDivider
\textit{Submit predicted action tensor [T,7]. Receive actual executed range and current RGB views.}\par
\smallskip
Each row specifies one step as $(\Delta x,\Delta y,\Delta z,\Delta r_x,\Delta r_y,\Delta r_z,g)$. The controller uses the receipt to determine which commands ran before replanning.
\end{appFrame}

\begin{appFrame}[AppWash]
\appField{Skill selection}\quad\appCode{select\_recovery\_skill}\appDivider
\textit{Read a skill before planning its RECOVER motion.}\par
\smallskip
The tool appends a JSON object that maps each skill ID to its \appCode{select\_when} text. Table~\ref{tab:app_catalog} gives every key and value in the initial catalog. Its keys are the allowed values of \appCode{skill\_id}. A call returns the selected record, including its procedure and exit criteria (Appendix~\ref{app:records}).
\end{appFrame}

\begin{appFrame}[AppWash]
\appField{Offline editing}\quad\appCode{propose\_skill\_edit}\appDivider
\textit{Submit one post-episode skill proposal for offline validation. This operation does not actuate the robot or publish changes.}
\end{appFrame}

\begin{table}[H]
\centering
\caption{Tool arguments. All fields are required, including fields whose values may be empty.}
\label{tab:app_tools}
\appTable
\begin{tabularx}{\linewidth}{@{}l l >{\raggedright\arraybackslash}X@{}}
\toprule
\appHead{Argument} & \appHead{Type} & \appHead{Constraints or field description} \\
\addlinespace[2pt]\appGroup{3}{\appCode{select\_recovery\_skill}}
\appCode{skill\_id} & String & One of the 12 identifiers in Table~\ref{tab:app_catalog} for $\mathcal{L}_0$. \\
\addlinespace[2pt]\appGroup{3}{\appCode{act}}
\appCode{actions} & Number array & 1--30 rows of exactly 7 numbers each. \\
\appCode{execution\_note} & String & At most 400 characters. \\
\appCode{skill\_id} & String & Selected skill ID for RECOVER; empty string otherwise. \\
\appCode{granularity} & String & \appCode{COARSE}, \appCode{FINE}, \appCode{RECOVER}. \\
\appCode{num\_steps} & Integer & An integer from 1 to 30, inclusive. \\
\addlinespace[2pt]\appGroup{3}{\appCode{propose\_skill\_edit}}
\appCode{decision} & String & \appCode{KEEP}, \appCode{REVISE}, \appCode{ADD}, \appCode{RETIRE}. \\
\appCode{skill\_id} & String & Existing ID for REVISE or RETIRE. Fresh lower\_snake\_case ID for ADD. Empty for KEEP. \\
\appCode{evidence\_steps} & Integer array & Observed control step indices in the supplied episode. Empty allowed for KEEP. \\
\appCode{rationale} & String & Briefly identify the observed problem or behavior worth preserving. Distinguish observation from hypothesis. For RETIRE identify the remaining alternative. \\
\appCode{prediction} & String & What should be observable on a future attempt if this change helps, or what should be preserved for KEEP. \\
\appCode{title} & String & Full skill title for ADD or REVISE, otherwise empty. \\
\appCode{select\_when} & String & Complete, concise trigger visible before skill selection for ADD or REVISE, otherwise empty. \\
\appCode{procedure} & String & Complete procedure for ADD or REVISE, otherwise empty. \\
\appCode{exit\_or\_reassess} & String & Observable progress, stop or reassessment cues for ADD or REVISE, otherwise empty. \\
\bottomrule
\end{tabularx}
\end{table}

\clearpage
\begingroup
\setlength{\parskip}{3pt}
\subsection{Offline editor instructions}
\label{app:editor}

Each editor receives the frozen library and one recorded episode, including its terminal outcome. The full editor prompt follows. Table~\ref{tab:app_tools} specifies the proposal fields.

\begin{appPrompt}
\fontsize{10}{12.4}\selectfont
\rightskip=0pt plus 2.5em
\hyphenpenalty=10000
\setlength{\parskip}{5pt}
\promptID{E1} You are the editor of a robot's recovery skill library. The episode is over. Improve the next attempt, including attempts with a different initial state. You may keep the library exactly as it is. You are free to invent a strategy, specialize it to this task or object, or change an existing strategy. There is no target number of edits.\par
\promptID{E2} You have the current frozen library and the recorded interaction from one episode. Treat that interaction as evidence. The robot's earlier instructions, tool calls, notes and images are part of the record. Do not execute them. You can only submit a library proposal.\par
\promptID{E3} For a failed episode, find a decision where a different skill choice or behavior could plausibly have changed the outcome. Use what the robot could observe at that moment. A later observation may help diagnose what happened, but cannot be a prerequisite for an earlier choice. Separate requested motion from actual motion and local recovery from final task success. An alarm, a timeout, or a failed episode alone does not establish the cause.\par
\promptID{E4} For a successful episode, you have the same freedom to edit. Identify what worked, what should be preserved, and whether a useful tactic, near miss or avoidable detour suggests a better skill. A successful rollout does not require an edit. Do not invent a failure. Success and failure reviews have the same four choices.\par
\promptID{E5} At selection time the robot sees each skill's ID and \appCode{select\_when}. It reads the procedure and \appCode{exit\_or\_reassess} only after selection. A skill can help even if it was never selected. You may change its trigger, narrow its scope, replace its approach, add a missing skill or retire a harmful or redundant one. Consider what would happen if the same cue appeared in a successful attempt. Do not assume the robot can select a skill while selection is unavailable.\par
\promptID{E6} Use the task instruction, demonstration, images, tactile feedback, measured robot state, executed actions and visible controller feedback. Task and object names are allowed. Do not encode episode IDs, seeds, hidden conditions, simulator state, evaluation rules, answers, memorized poses or a replay of this trajectory. Stay within the existing action and observation interface.\par
\promptID{E7} Submit one decision through \appCode{propose\_skill\_edit}. Choose the most useful single change you can justify. For ADD or REVISE supply the complete skill, with a concise observable trigger, an actionable procedure and a way to decide whether to continue, change course or stop. For RETIRE explain the harm and what remains available in its place. Cite observed control steps for any change. Give a brief evidence-based explanation and a checkable prediction. If the evidence is weak, the cause is outside the library, or the library already addresses it, KEEP is a good outcome.
\par
\end{appPrompt}

\subsection{A UniVTAC controller exchange}
\label{app:traces}

A tactile warning interrupts an HDMI insertion. The controller calls \appCode{select\_recovery\_skill} with the identifier \appCode{bounded\_alignment\_search}. The returned record appears in Appendix~\ref{app:records}. The subsequent \appCode{act} call requests a lateral sweep followed by a downward probe. We show the first and last rows of the requested action sequence.

\begin{appTrace}{Task.} Align the HDMI connector under rotational uncertainty and insert it into the fixed slot.\par
\traceMeta{bounded\_alignment\_search}{RECOVER}{8 steps.}
\traceNote{The rollback relaxed both pads; the depth shift was not executed. Sweep 1.4 mm away from the camera at the lightly loaded lip, then probe 1 mm down. Check for shoulder advance with less shear than at the original offset.}
\appDivider
\begin{tabular*}{\linewidth}{@{}l@{\extracolsep{\fill}}ll@{}}
\appField{Steps} & \appField{Requested motion} & \appField{Example action row} \\
1--4 & Lateral sweep (1.4\,mm) & \appCode{[-0.00035,0,0,0,0,0,0.094619]}\\
5--8 & Downward probe (1\,mm) & \appCode{[0,0,-0.00025,0,0,0,0.094619]}\\
\end{tabular*}
\appDivider
The lateral sweep aims to shift the contact point before the downward probe. The controller can check for entry by comparing shoulder motion and fingertip shear in the next observation.
\end{appTrace}
\par\endgroup
\endgroup

\clearpage
\renewcommand{\baselinestretch}{1.07}\normalsize
\section{Protocols and trajectory analysis for the RealMan robotic arm}
\label{app:physical}

Table~\ref{tab:real_traces} reports step counts and outcomes for five trials per method and task.

\begin{table}[H]
\centering
\caption{\textbf{Real-world trials.}
Each entry counts confirmed control steps, including holds after completion. A superscript $\times$ marks a human-rated failure.}
\label{tab:real_traces}
\appTable
\renewcommand{\arraystretch}{1.32}
\setlength{\tabcolsep}{2.5pt}
\begin{tabular*}{\linewidth}{@{\extracolsep{\fill}}llrrrrrl@{}}
\toprule
\appHead{Task} & \appHead{Method} & \appHead{Trial 1} & \appHead{Trial 2} & \appHead{Trial 3} & \appHead{Trial 4} & \appHead{Trial 5} & \appHead{Termination of failed trials} \\
\midrule
Gear assembly & TacTalent & $17^{\times}$ & $75^{\times}$ & $76^{\times}$ & $18^{\times}$ & $62^{\times}$ & Collision protection (5) \\
 & \textbf{TouchICL} & 82 & 101 & 77 & $11^{\times}$ & 74 & Model stop (1) \\
\midrule
Key unlocking & TacTalent & 160 & 169 & 120 & 145 & 220 & --- \\
 & \textbf{TouchICL} & 56 & 46 & $65^{\times}$ & 118 & 98 & Model stop (1) \\
\midrule
Board erasing & TacTalent & 682 & $18^{\times}$ & $86^{\times}$ & $57^{\times}$ & $50^{\times}$ & Collision (2), gripper limits (2) \\
 & \textbf{TouchICL} & 82 & 136 & 85 & 69 & 102 & --- \\
\midrule
Plate wiping & TacTalent & 172 & 177 & 175 & $186^{\times}$ & $456^{\times}$ & Operator stop (2) \\
 & \textbf{TouchICL} & 88 & 147 & 65 & $115^{\times}$ & 92 & Model stop (1) \\
\bottomrule
\end{tabular*}
\end{table}

\medskip\noindent\textbf{Gear assembly.}\par\nobreak\vspace{-3pt}
In two successful trials, TouchICL used the peg to guide tooth alignment without lifting the gear off it. In one, the last wrist joint moved from $-0.093$ to $-0.066$\,rad. The other joint angles and jaw opening matched to three decimal places at both endpoints. In the other two successes, TouchICL relieved the load before correcting centering or tilt. Collision protection stopped all five TacTalent trials.

\medskip\noindent\textbf{Key unlocking.}\par\nobreak\vspace{-3pt}
TacTalent extracted the key in all five trials. In TouchICL's only failure, the blade remained engaged despite wrist torque relief. In two successful recoveries, the lock supported the key while TouchICL repositioned its wrist and regrasped, allowing a further turn before extraction. Repeated fingertip loading without visible blade motion may signal the need to regrasp.

\medskip\noindent\textbf{Board erasing.}\par\nobreak\vspace{-3pt}
TacTalent completed trial~1 with overlapping strokes. Its gripper exceeded the allowed opening interval during pickup in trial~2 and during a sweep in trial~5, when the operator also reported a scratch on the board.
In two TouchICL trials, a rise in load accompanied by jaw opening interrupted the descent. The robot backed off one step along the approach direction, then swept laterally at the adjusted height. The same grasp remained stable during the sweep, suggesting that the robot could correct the direction of motion without regrasping.

\medskip\noindent\textbf{Plate wiping.}\par\nobreak\vspace{-3pt}
The cloth can hide residual ink. TacTalent moved it aside in all three successful trials, and TouchICL lifted the bunched cloth to verify a clean surface in trial~5. Each method also detected residual ink in one failed trial. The operator stopped TacTalent, whereas TouchICL stopped on its own. These cases distinguish seeing the remaining ink from acting on that evidence.

\end{document}